\pdfoutput=1
\documentclass[11pt,letterpaper]{article}
\usepackage{amsmath,amsthm}
\usepackage{algorithm,algpseudocode}
\usepackage{tencent}
\usepackage{pict2e,microtype}
\usepackage{colortbl,multirow,longtable}
\usepackage{capt-of}
\usepackage{enumitem}
\usepackage{subcaption}
\usepackage{flafter,placeins,needspace}
\usepackage{wrapfig}
\usepackage{aliascnt}

\input{notation}
\definecolor{linkblue}{rgb}{0.21,0.49,0.74}
\definecolor{tablegain}{HTML}{008932}
\definecolor{tableloss}{HTML}{E9152D}

\counterwithin{theorem}{section}

\newaliascnt{proposition}{theorem}
\newtheorem{proposition}[proposition]{Proposition}
\aliascntresetthe{proposition}
\newtheorem{assumption}{Assumption}[section]

\newtheorem{remark}{Remark}[section]

\crefname{section}{Sec.}{Secs.}
\Crefname{section}{Sec.}{Secs.}
\crefname{subsection}{Sec.}{Secs.}
\Crefname{subsection}{Sec.}{Secs.}
\crefname{figure}{Fig.}{Figs.}
\Crefname{figure}{Fig.}{Figs.}
\crefname{subfigure}{Fig.}{Figs.}
\Crefname{subfigure}{Fig.}{Figs.}
\crefname{table}{Tab.}{Tabs.}
\Crefname{table}{Tab.}{Tabs.}
\crefname{algorithm}{Alg.}{Algs.}
\Crefname{algorithm}{Alg.}{Algs.}
\crefname{theorem}{Thm.}{Thms.}
\Crefname{theorem}{Thm.}{Thms.}
\crefname{proposition}{Prop.}{Props.}
\Crefname{proposition}{Prop.}{Props.}
\crefname{assumption}{Assump.}{Assumps.}
\Crefname{assumption}{Assump.}{Assumps.}
\crefname{remark}{Rem.}{Rems.}
\Crefname{remark}{Rem.}{Rems.}

\crefformat{equation}{#2(#1)#3}
\crefrangeformat{equation}{#3(#1)#4--#5(#2)#6}
\crefmultiformat{equation}{#2(#1)#3}{ and #2(#1)#3}
  {, #2(#1)#3}{, and #2(#1)#3}
\newcommand{\secref}[1]{\cref{#1}}
\newcommand{\figref}[1]{\cref{#1}}
\newcommand{\figrangeref}[2]{\crefrange{#1}{#2}}
\newcommand{\tabref}[1]{\cref{#1}}

\newcommand{\thmref}[1]{\cref{#1}}
\newcommand{\propref}[1]{\cref{#1}}

\newcommand{\appref}[1]{\hyperref[#1]{App.~\ref*{#1}}}
\newcommand{\eqsref}[1]{\cref{#1}}

\setcitestyle{citesep={,},yysep={,}}
\newif\ifappendixcontents
\AtBeginDocument{%
  \let\appendixaddtocontents\addtocontents
  \renewcommand{\addtocontents}[2]{%
    \ifappendixcontents\appendixaddtocontents{#1}{#2}\fi}}

\let\texchlogo\paperlogo
\renewcommand{\paperlogo}{%
  \texchlogo\hspace{4.8mm}%
  \raisebox{0.5bp}[0pt][0pt]{%
    \includegraphics[height=11.875mm]{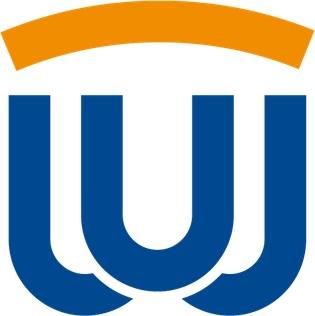}}}

\title{\method{}: Scalable and Online Reinforcement Learning for Few-step Diffusion Models}
\author{%
  \textbf{Zhenglin Cheng}\textsuperscript{1,2,3,4}\quad
  \textbf{Peng Sun}\textsuperscript{1,3,4}\quad
  \textbf{Jun Xie}\textsuperscript{1,2,3,4}\quad
  \textbf{Jiacheng Liu}\textsuperscript{5}\\
  \textbf{Jiaming Liu}\textsuperscript{4,*}\quad
  \textbf{Jiaqi Wang}\textsuperscript{2}\quad
  \textbf{Tao Lin}\textsuperscript{3,\dag}}
\paperaffiliations{%
  \textsuperscript{1}Zhejiang University\quad
  \textsuperscript{2}SII\quad
  \textsuperscript{3}Westlake University\quad
  \textsuperscript{4}Tencent\quad
  \textsuperscript{5}MBZUAI}
\papernotes{\textsuperscript{*}Project Lead\quad\textsuperscript{\dag}Corresponding Author}
\paperdate{}
\paperurl{}
\hypersetup{
  pdftitle={DiffusionPOND: Scalable and Online Reinforcement Learning for Few-step Diffusion Models},
  pdfauthor={Zhenglin Cheng, Peng Sun, Jun Xie, Jiacheng Liu, Jiaming Liu, Jiaqi Wang, Tao Lin}
}

\begin{document}
\raggedbottom
\maketitle
\begin{abstract}
Reinforcement learning (RL) directly on few-step generators reduces rollout cost and avoids the reward degradation incurred when multi-step RL is followed by distillation.
However, existing few-step RL methods still rely on pretrained teachers, composite training objectives, reward gradients or learned proxies, or explicit policy likelihoods.
To eliminate these dependencies, we introduce \method{}, an online RL framework for few-step generators based solely on distribution matching over rollouts from the evolving policy.
Using black-box rewards, \method{} ranks rollouts into positive and negative distributions and matches a mixture of the online and negative distributions to the positive target, pulling the generator toward high-reward outputs while pushing it away from low-reward ones.
In text-to-image RL at four function evaluations (NFE~$=4$) on SD3.5-M-Turbo, \method{} leads few-step baselines on six of seven metrics and ranks among the top two methods on five of seven metrics against 40-step RL baselines.
In text-to-video RL at NFE~$=4$ on Wan2.1, \method{} outperforms both multi-step and few-step baselines at 1.3B with a VBench score of 84.25, and scales to 14B to improve Gemini-judged test-set video quality by 20.1\% over the four-step initialization and 10.9\% over the 50-step base model.
Scaling further to 33B MiniMax-H3 for joint audio--video RL at NFE~$=6$, \method{} effectively reinforces the Pika initialization and achieves competitive performance among open-source few-step H3 models.
Beyond bidirectional generators, \method{} also directly reinforces autoregressive video models, providing a simple and scalable RL framework across few-step generative paradigms.

\smallskip
\noindent\makebox[1.25em][c]{\raisebox{-0.18em}{\includegraphics[height=1.0em]{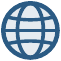}}}\,\textbf{Project Page:} \url{https://zhenglin-cheng.com/diffusion_pond}
\\
\makebox[1.25em][c]{\raisebox{-0.18em}{\includegraphics[height=1.0em]{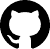}}}\,\textbf{Code:} \url{https://github.com/Tencent-TEXCH/DiffusionPOND}
\\
\makebox[1.25em][c]{\raisebox{-0.18em}{\includegraphics[height=1.0em]{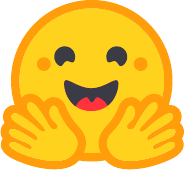}}}\,\textbf{Models:} \url{https://huggingface.co/Tencent-TEXCH/DiffusionPOND}
\end{abstract}

\section{Introduction}
\label{sec:intro}
\paragraph{Why perform RL directly on few-step generators?}
Multi-step diffusion reinforcement learning (RL) methods such as DDPO~\citep{black2024ddpo}, Flow-GRPO~\citep{liu2025flowgrpo}, and DiffusionNFT~\citep{zheng2025diffusionnft} require many denoising steps per rollout, incurring high sampling cost.
Distilling a reinforced multi-step model adds a second optimization stage that can erode the reward gains achieved during RL.
Direct few-step RL therefore reduces rollout cost and avoids reward degradation from subsequent distillation (see e.g.\ \tabref{tab:rl_distillation_order}).

\paragraph{Can multi-step RL directly optimize a distilled generator?}
Many flow-based multi-step RL objectives assume that the generator predicts an instantaneous velocity field along a probability-flow ODE, whereas a distilled few-step generator parameterizes a direct multi-step jump.
Applying such updates directly can disrupt the distilled few-step mapping and make optimization inefficient or unstable.
For example, Flow-GRPO~\citep{liu2025flowgrpo} requires a valid flow field for marginal-preserving stochastic transitions, and DiffusionNFT~\citep{zheng2025diffusionnft} trains the generator as an instantaneous velocity predictor.
Reusing these objectives requires a distilled generator that still yields instantaneous velocities, as in MeanFlowNFT~\citep{huang2026meanflownft} for MeanFlow~\citep{geng2025meanflow}, restricting direct reuse on generators distilled with other objectives such as Distribution Matching Distillation (DMD)~\citep{yin2024dmd2,yin2024dmd}.

\paragraph{What do existing few-step RL methods combine?}
Most few-step RL methods rely on combinations of three common mechanisms (detailed in \appref{sec:related_work}):
\begin{itemize}[leftmargin=*,nosep]
\item \textbf{Pretrained teacher matching:} retaining pretrained teacher scores to regularize or tilt the generator, as in DMDR~\citep{jiang2025dmdr}, TDM-R1~\citep{luo2026tdmr1}, RTDMD~\citep{huang2026rtdmd}, and DIDR~\citep{wu2026didr}.
\item \textbf{Reward or proxy backpropagation:} differentiating rewards directly, as in DMDR~\citep{jiang2025dmdr} via ReFL~\citep{xu2023imagereward} and RTDMD~\citep{huang2026rtdmd}, or through learned proxy rewards, as in LaSRO~\citep{jia2025lasro} and TDM-R1~\citep{luo2026tdmr1}.
\item \textbf{Policy likelihoods and density ratios:} optimizing transition or output likelihood ratios, as in RTDMD~\citep{huang2026rtdmd}, RLCM~\citep{oertell2024rlcm}, PSO~\citep{miao2024pso}, and FestDPO~\citep{lee2026festdpo}.
\end{itemize}

\begin{wrapfigure}[11]{r}{0.35\linewidth}
\vspace{-0.7\baselineskip}
\centering
\includegraphics[width=\linewidth]{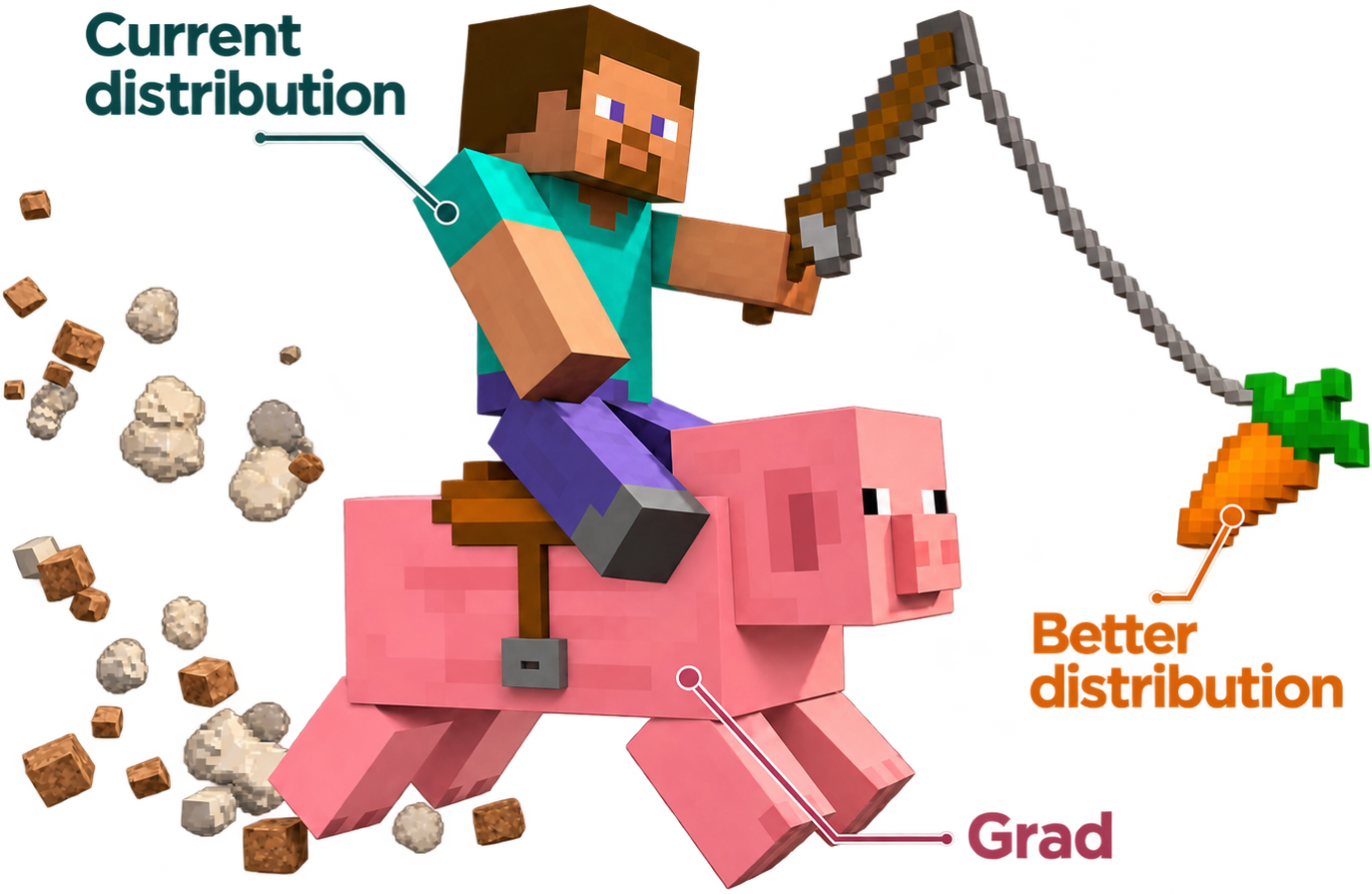}
\caption{\textbf{An interesting meme to illustrate \method{}.}}
\label{fig:carrot_intuition}
\vspace{-0.5\baselineskip}
\end{wrapfigure}
\begin{figure*}[t]
\centering
\includegraphics[width=\textwidth]{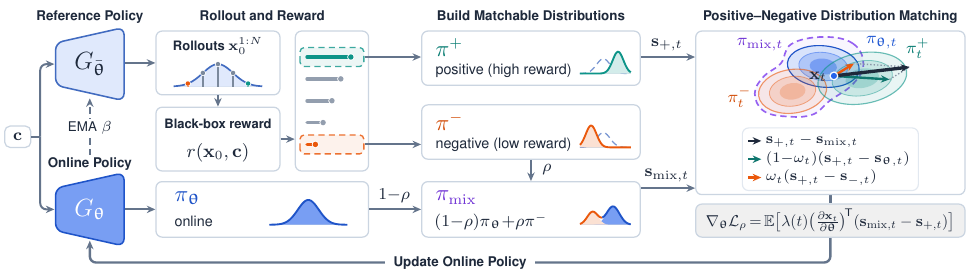}
\caption{\textbf{\method{}: positive--negative distribution matching.} Black-box rewards score evolving EMA rollouts into positive and negative distributions, and score critics match the online--negative mixture to the positive target for attraction and contrast.}
\label{fig:bondmd_method}%
\end{figure*}

\paragraph{Our approach: \method{}.}
We aim to reinforce few-step generators without pretrained teachers, composite training objectives, reward gradients or learned proxies, or explicit policy likelihoods.
Viewing RL as transporting the policy toward a higher-reward distribution, we construct that target directly from reward-selected rollouts of the evolving policy.
To this end, we introduce \method{}, an online RL framework for few-step generators (\figref{fig:carrot_intuition} and \figref{fig:bondmd_method}).
Using black-box rewards, \method{} ranks rollouts from an exponential moving average (EMA) reference policy into evolving positive and negative distributions, trains auxiliary critics to estimate their noisy scores, and matches a mixture of the online and negative distributions to the positive target.
This single generator update combines online-to-positive attraction with optional positive--negative contrast, decoupling off-policy rollout collection from online generator updates and applying across diverse distilled generators without velocity-field constraints or warm-up.

\paragraph{Core contributions.}
Our contributions are threefold:
\begin{itemize}[leftmargin=*,nosep,beginpenalty=10000]
\item \textbf{Teacher-free online RL for few-step generators.} \method{} reinforces few-step generators through a single distribution-matching generator objective over reward-ranked policy rollouts, removing external teachers, composite generator objectives, reward gradients or proxies, and policy likelihoods.
\item \textbf{Mechanistic analysis of attraction--contrast dynamics.} We derive the mixture reverse-KL gradient, decompose it into online-to-positive attraction and positive--negative contrast, and link rank selection, negative weighting, and EMA reference lag to training behavior through gradient analysis and ablations.
\item \textbf{Scalable validation across modalities, scales, and architectures.} At four function evaluations (NFE~$=4$), \method{} leads few-step baselines on six of seven image metrics on SD3.5-M-Turbo~\citep{tensorart_sd35turbo}, reaches a VBench~\citep{huang2024vbench} total score of 84.25 on Wan2.1-1.3B~\citep{wan2025wan}, and generalizes across rCM~\citep{zheng2026rcm}, AnyFlow~\citep{gu2026anyflow}, and SMD~\citep{zhang2026smd} generators. Scaling to larger models, it improves Wan2.1-14B Gemini-judged test-set video quality by 20.1\% over initialization (10.9\% over the 50-step base) at NFE~$=4$, and effectively reinforces 33B MiniMax-H3~\citep{minimax2026h3} from Pika~\citep{pika2026flex} for joint audio--video generation at NFE~$=6$ with competitive performance among open-source few-step H3 models. Beyond bidirectional models, \method{} also directly reinforces Stage~2 autoregressive video generators.
\end{itemize}

\section{Preliminary}
\label{sec:preliminary}

\subsection{Diffusion and Flow Models}
\label{sec:prelim_diffusion}
Diffusion models, including DDPM~\citep{ho2020ddpm} and score-based generative models~\citep{song2021scorebased}, generate samples by reversing a forward noising process. For clean data $\vx_0\sim p_0$, Gaussian noising takes the form $\vx_t=\alpha_t\vx_0+\sigma_t\vz$, where $t\in[0,1]$, $\alpha_t,\sigma_t$ are noise schedules, $\vz\sim\Normal(\vzero,\mI)$ is independent noise, and $\mI$ is the identity matrix. Flow matching~\citep{lipman2023flow} learns a velocity field along the noising path. We use the linear-path specialization $\alpha_t=1-t$ and $\sigma_t=t$:
\begin{equation}
    \vx_t=(1-t)\vx_0+t\vz.
    \label{eq:forward_noising}
\end{equation}
We train the velocity field $\vv_{\vtheta}$ with
\begin{equation}
    \mathcal{L}_{\mathrm{FM}}(\vtheta)
    =\EEb{t,\vx_0,\vz}{\norm{\vv_{\vtheta}(\vx_t,t)-(\vz-\vx_0)}_2^2},
    \label{eq:flow_matching}
\end{equation}
where $\vtheta$ denotes trainable parameters and $t\sim\mathcal U(0,1)$ is independent of $\vx_0,\vz$. The optimum $\vv^*(\vx_t,t)=\Eb{\vz-\vx_0\mid\vx_t,t}$ determines the score of $p_t$, the distribution of $\vx_t$:
\begin{equation}
    \vscore_{\mathrm{data},t}(\vx_t):=\nabla_{\vx_t}\log p_t(\vx_t)
    =-\frac{\vx_t+(1-t)\vv^*(\vx_t,t)}{t},\quad 0<t<1.
    \label{eq:velocity_score}
\end{equation}

\subsection{Policy Gradient for Diffusion Models}
\label{sec:prelim_pg}
For condition $\vc$ and scalar reward $r(\vx_0,\vc)$, RL maximizes $J(\vtheta)=\Eb{r(\vx_0,\vc)}$, averaging policy outputs and a fixed distribution of conditions. DDPO~\citep{black2024ddpo} models $K$ denoising steps at $0=t_0<\cdots<t_K=1$ as Gaussian transition policies. With a parameter-independent initial noise distribution, the on-policy gradient is
\begin{equation}
    \nabla_{\vtheta}J
    =\Eb{\sum_{j=1}^{K} A_j\,
    \nabla_{\vtheta}\log\pi_{\vtheta}
    (\vx_{t_{j-1}}\mid\vx_{t_j},\vc)}.
    \label{eq:policy_gradient}
\end{equation}
Here $\pi_{\vtheta}(\vx_{t_{j-1}}\mid\vx_{t_j},\vc)$ is the transition density. The expectation averages current-policy trajectories and conditions. The advantage $A_j=r(\vx_0,\vc)-b_j(\vx_{t_j},\vc)$ uses an action-independent baseline $b_j$.

Flow-GRPO~\citep{liu2025flowgrpo} requires a valid flow field for ODE-to-SDE conversion. DiffusionNFT~\citep{zheng2025diffusionnft} avoids transition likelihoods but uses velocity regression.

\subsection{Distribution Matching Distillation}
\label{sec:prelim_dmd}
Distribution Matching Distillation (DMD)~\citep{yin2024dmd2,yin2024dmd} trains $\vx_0=G_{\vtheta}(\vz,\vc)$ by matching its output policy $\pi_{\vtheta}$ to a fixed teacher $\pi_{\mathrm{tar}}$:
\begin{equation}
    \mathcal{L}_{\mathrm{DM}}(\vtheta)
    =\EEb{t}{\lambda(t)\,
    \KL\!\left(\pi_{\vtheta,t}\|\pi_{\mathrm{tar},t}\right)},
    \label{eq:dmd_objective}
\end{equation}
Here $\KL$ denotes KL divergence, $t\sim\mathcal U(0,1)$, and $\lambda(t)\geq0$. Noisy marginals follow \eqref{eq:forward_noising} with independent standard Gaussian draws $\vz,\vz'$ for generation and noising, respectively. Here $\vz$ collects initial and intermediate sampling noise, while $\vz'$ is independent forward-noising noise with the shape of $\vx_0$. We suppress condition $\vc$.
\begin{equation}
    \nabla_{\vtheta}\mathcal{L}_{\mathrm{DM}}
    =\EEb{t,\vz,\vz'}{\lambda(t)
    \left(\frac{\partial\vx_t}{\partial\vtheta}\right)^{\!\mathsf T}
    \big(\vscore_{\vtheta,t}-\vscore_{\mathrm{tar},t}\big)}.
    \label{eq:dmd_gradient}
\end{equation}
Here $\vscore_{\vtheta,t}=\nabla_{\vx_t}\log\pi_{\vtheta,t}$ and $\vscore_{\mathrm{tar},t}=\nabla_{\vx_t}\log\pi_{\mathrm{tar},t}$ denote scores at $\vx_t$. In practice, an auxiliary critic estimates the online score, and the teacher--online score difference guides generator updates through a stop-gradient regression loss.

\section{Method}
\label{sec:method}
\subsection{Problem Setup}
\label{sec:problem_setup}

\paragraph{Online RL as distribution transport.}
We formulate online RL as iterative distribution transport that shifts the generator's output distribution toward higher-reward regions. Given a condition $\vc$ and sampling noise $\vz$, the few-step generator $\vx_0=G_{\vtheta}(\vz,\vc)$ induces an output policy $\pi_{\vtheta}$ without requiring tractable transition densities. Our objective is to maximize $J(\vtheta)=\Eb{r(\vx_0,\vc)}$, the expected black-box reward over generated outputs and conditions, relying only on scalar evaluations rather than reward gradients. In each round, a sampling policy tracking $\pi_{\vtheta}$ generates $N\geq1$ candidate outputs per condition, whose rewards guide the policy update and shape subsequent sampling.

\paragraph{Transporting beyond pretrained teachers.}
The matching target need not come from a pretrained teacher. In \eqsref{eq:dmd_objective,eq:dmd_gradient}, $\pi_{\mathrm{tar}}$ can be any distribution with the required noisy scores, making a pretrained teacher only one choice. For online RL, reward-evaluated rollouts supply an evolving high-reward target, turning distribution matching into online policy improvement.

\paragraph{Positive attraction and negative contrast.}
The positive distribution $\pipos$ defines the improvement target, while the negative distribution $\pineg$ offers optional contrastive guidance. Reward-guided selection builds these normalized distributions from high- and low-reward rollouts, with expected rewards no lower and no higher than those of the sampling policy (\propref{prop:selection}). Unlike rejection fine-tuning (RFT)~\citep{zheng2025diffusionnft}, which uses only positive samples, we match an online--negative mixture $\pi_{\mathrm{mix}}$ to $\pipos$, pairing high-reward attraction with low-reward repulsion. Both selected distributions stay fixed during updates and refresh from new rollouts between rounds.

\subsection{Positive--Negative Distribution Matching}
\label{sec:method_derivation}

\paragraph{Learning reward-guided distribution critics.}
For a clean output $\vx_0\sim\pi$, we draw independent $t\sim\mathcal U(0,1)$ and $\vz'\sim\Normal(\vzero,\mI)$, form $\vx_t=(1-t)\vx_0+t\vz'$, and train the critic $\vv_{\vphi}$ with
\begin{equation}
 \mathcal L_{\mathrm{aux}}(\vphi;\pi)
 =\EEb{\vx_0\sim\pi,t,\vz'}{
 \norm{\vv_{\vphi}(\vx_t,t)-(\vz'-\vx_0)}_2^2},
 \label{eq:auxiliary_loss}
\end{equation}
We fit a positive critic to $\pipos$ and a mixture critic to $\pi_{\mathrm{mix}}=(1-\rho)\pi_{\vtheta}+\rho\pineg$, with $0\leq\rho\leq1$. The positive critic uses high-reward reference outputs, while the mixture critic combines fresh online outputs with low-reward reference outputs:
\begingroup
\setlength{\abovedisplayskip}{4pt}
\setlength{\belowdisplayskip}{4pt}
\setlength{\jot}{1pt}
\begin{align}
\mathcal L_{\mathrm{aux}}^+(\vphi_+)
 &=\mathcal L_{\mathrm{aux}}(\vphi_+;\pipos),
\label{eq:auxiliary_positive_loss}\\
\mathcal L_{\mathrm{aux}}^{\mathrm{mix}}(\vphi_{\mathrm{mix}})
 &=(1-\rho)\mathcal L_{\mathrm{aux}}(\vphi_{\mathrm{mix}};\pi_{\vtheta})
   +\rho\mathcal L_{\mathrm{aux}}(\vphi_{\mathrm{mix}};\pineg).
\label{eq:auxiliary_mixture_loss}
\end{align}
\endgroup
We sample detached online and negative outputs with probabilities $1-\rho$ and $\rho$, holding both generators fixed. Via \eqref{eq:velocity_score}, $\vv_{\vphi_+}$ and $\vv_{\vphi_{\mathrm{mix}}}$ estimate the scores $\vscore_{+,t}=\nabla_{\vx_t}\log\pipos_t$ and $\vscore_{\mathrm{mix},t}=\nabla_{\vx_t}\log\pi_{\mathrm{mix},t}$, respectively.

\begin{algorithm}[!t]
\caption{\method{}: Online Reinforcement Learning for Few-step Diffusion Models}
\label{alg:bend}
\small
\begingroup
\algrenewcommand{\algorithmiccomment}[1]{\textcolor{black!50}{\textit{// #1}}}
\begin{algorithmic}[1]
\Statex \textbf{Require:} Few-step policy $\pi_{\vtheta}$, reward $r(\vx_0,\vc)$, condition dataset.
\Statex \textbf{Settings:} Candidate count $N\geq1$, EMA decay $\beta\in[0,1]$, negative weight $\rho\in[0,1]$.
\Statex \textbf{Initialize:} Reference $\vthetaema\gets\vtheta$ and critics $\vv_{\vphi_+},\vv_{\vphi_{\mathrm{mix}}}$.
\For{each training round}
  \Statex \hspace*{\algorithmicindent}\Comment{Rollout and reward}
  \For{each sampled condition $\vc$}
    \State Rollout $\vx_0^{1:N}\sim\pi_{\vthetaema}$ and score $r(\vx_0^i,\vc)$, $i=1,\ldots,N$
    \State Select high- and low-reward outputs for $\pipos$ and $\pineg$
    \State Sample online outputs $\vx_0\sim\pi_{\vtheta}$
  \EndFor
  \Statex \hspace*{\algorithmicindent}\Comment{Positive critic}
  \State Fit $\vv_{\vphi_+}$ via \eqref{eq:auxiliary_positive_loss} on detached $\pipos$ outputs
  \Statex \hspace*{\algorithmicindent}\Comment{Mixture critic}
  \State Fit $\vv_{\vphi_{\mathrm{mix}}}$ via \eqref{eq:auxiliary_mixture_loss} on detached $(1-\rho)\pi_{\vtheta}+\rho\pineg$ samples
  \Statex \hspace*{\algorithmicindent}\Comment{Positive--negative distribution matching}
  \State Freeze critics and draw $t\sim\mathcal U(0,1)$, $\vz'\sim\Normal(\vzero,\mI)$
  \State Replay $\vx_0$ with gradients into $\vx_t=(1-t)\vx_0+t\vz'$
  \State Query $\vv_{\vphi_+}$ and $\vv_{\vphi_{\mathrm{mix}}}$ for $\vscore_{+,t}$ and $\vscore_{\mathrm{mix},t}$ via \eqref{eq:velocity_score}
  \State Update $\pi_{\vtheta}$ with \eqref{eq:generator_surrogate}
  \Statex \hspace*{\algorithmicindent}\Comment{EMA update}
  \State Soft-update $\vthetaema\gets\beta\vthetaema+(1-\beta)\vtheta$
\EndFor
\Statex \textbf{Output:} Optimized policy $\pi_{\vtheta}$.
\end{algorithmic}
\endgroup
\end{algorithm}

\paragraph{Transporting the online--negative mixture.}
We apply the DMD objective in \secref{sec:prelim_dmd} to match $\pi_{\mathrm{mix}}$ to $\pipos$, holding $\pipos$ and $\pineg$ fixed. Using the same noising process and noise-level weighting, the scaled loss and its generator gradient for $\rho<1$ are
\begingroup
\setlength{\abovedisplayskip}{4pt}
\setlength{\belowdisplayskip}{4pt}
\setlength{\jot}{1pt}
\begin{align}
 \mathcal L_{\rho}(\vtheta)
 &=\EEb{t}{\frac{\lambda(t)}{1-\rho}
   \KL\!\left(\pi_{\mathrm{mix},t}\|\pipos_t\right)},
 \label{eq:bend_objective}\\
 \nabla_{\vtheta}\mathcal L_{\rho}
 &=\Eb{\lambda(t)
 \left(\frac{\partial\vx_t}{\partial\vtheta}\right)^{\!\mathsf T}
 \big(\vscore_{\mathrm{mix},t}-\vscore_{+,t}\big)},
\label{eq:bend_gradient}
\end{align}
\endgroup
where $\lambda(t)=2t^2/(1-t)^2$ (\appref{sec:theory_surrogate}). For the generator update, we sample $\vx_0=G_{\vtheta}(\vz,\vc)$ from $\pi_{\vtheta}$ and re-noise it as $\vx_t=(1-t)\vx_0+t\vz'$. Querying both critics at this same $(\vx_t,t)$ gives the DMD surrogate
\begingroup
\setlength{\abovedisplayskip}{4pt}
\setlength{\belowdisplayskip}{4pt}
\begin{equation}
 \mathcal L_G(\vtheta)=\Eb{\norm{\vx_0-\sg(\vx_0+\vd)}_2^2},\qquad
 \vd=t\big[\vv_{\vphi_{\mathrm{mix}}}(\vx_t,t)-\vv_{\vphi_+}(\vx_t,t)\big],
 \label{eq:generator_surrogate}
\end{equation}
\endgroup
where $\sg$ stops gradients and expectations follow \eqref{eq:dmd_gradient}. In implementation, we normalize $\vd$ in the stopped target and truncate generator backpropagation via backward simulation (\appref{sec:theory_surrogate}).

\paragraph{Attraction--contrast score decomposition.}
The mixture score reveals how negative samples affect the update. Writing $\omega_t=\rho\pineg_t(\vx_t)/\pi_{\mathrm{mix},t}(\vx_t)\in[0,1]$ for the local negative fraction, we decompose the output descent direction as
\begingroup
\setlength{\abovedisplayskip}{4pt}
\setlength{\belowdisplayskip}{4pt}
\begin{equation}
\vscore_{+,t}-\vscore_{\mathrm{mix},t}
 =\underbrace{(1-\omega_t)
       (\vscore_{+,t}-\vscore_{\vtheta,t})}
       _{\text{online-to-positive attraction}}
 +\underbrace{\omega_t
       (\vscore_{+,t}-\vscore_{-,t})}
       _{\text{positive--negative contrast}}.
\label{eq:matching_decomposition}
\end{equation}
\endgroup
Here $\vscore_{\vtheta,t}$ and $\vscore_{-,t}$ denote online and negative scores at $\vx_t$, combining positive attraction with low-to-high contrast while moving only the online component. This direction reduces to online-to-positive attraction at $\rho=0$ and approaches pure contrast $\vscore_{+,t}-\vscore_{-,t}$ as $\rho\to1$.

\subsection{Practical Implementation}
\label{sec:method_implementation}
\paragraph{Soft update of reference policy.}
The reference generator $G_{\vthetaema}$ supplies rollouts for building $\pipos$ and $\pineg$ and stays fixed within each round to stabilize the target distributions. After each generator update, we smoothly track $\vtheta$ via EMA with decay $\beta\in[0,1]$: $\vthetaema\gets\beta\vthetaema+(1-\beta)\vtheta$.

\paragraph{Generator update schedule.}
Following DMD2~\citep{yin2024dmd2}, we use a 4:1 critic-to-generator update ratio, taking four gradient steps on both $\vv_{\vphi_+}$ and $\vv_{\vphi_{\mathrm{mix}}}$ per generator update. This schedule keeps both score critics well calibrated as the online policy and targets evolve.

\paragraph{Online rollout replay.}
For generator updates, we replay online rollouts $\vx_0\sim\pi_{\vtheta}$ with gradients and re-noise them with freshly sampled $t\sim\mathcal U(0,1)$ and $\vz'\sim\Normal(\vzero,\mI)$ instead of regenerating outputs at each step. Reusing rollouts improves data efficiency and reduces generation overhead.

\FloatBarrier

\section{Experiments}
\label{sec:experiments}

\subsection{Text-to-Image Generation}
\label{sec:text_to_image_rl}
\newsavebox{\rlImageCurves}
\newsavebox{\rlVideoCurves}
\sbox{\rlImageCurves}{\includegraphics{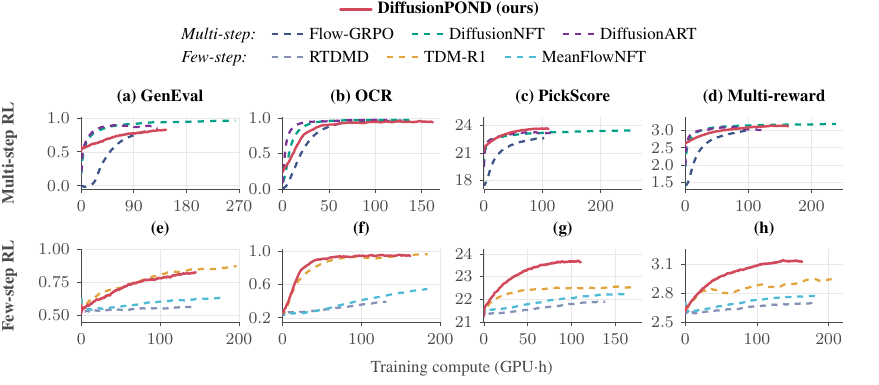}}
\sbox{\rlVideoCurves}{\includegraphics{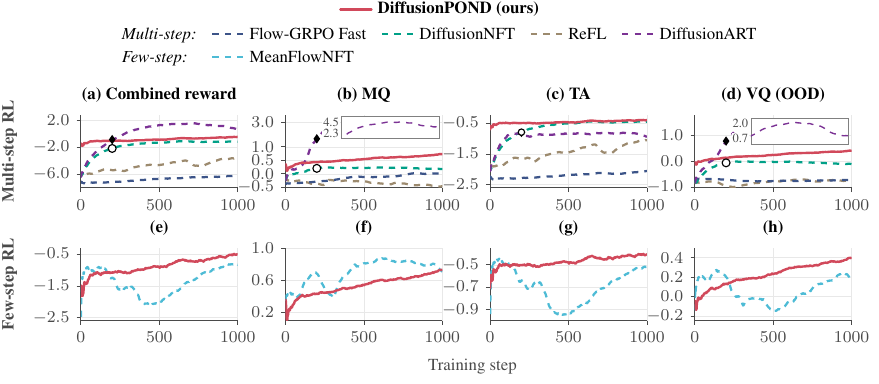}}
\edef\rlImageColumnWidth{\the\dimexpr\columnwidth\relax}
\edef\rlVideoColumnWidth{\the\dimexpr\columnwidth\relax}
\ExplSyntaxOn
\edef\rlCurveScale{
  \fp_eval:n{
    min(
      \dim_to_fp:n{\rlImageColumnWidth}/\dim_to_fp:n{\wd\rlImageCurves},
      \dim_to_fp:n{\rlVideoColumnWidth}/\dim_to_fp:n{\wd\rlVideoCurves}
    )
  }
}
\ExplSyntaxOff
\makeatletter
\newcommand{\pondflowRowBackdrop}{%
  \noalign{\vbox to 0pt{\color{linkblue!8}\hrule width\linewidth height\dimexpr\ht\@arstrutbox+\dp\@arstrutbox\relax\vss}}%
}
\makeatother
\newcommand{\imageRLComparison}{%
  \begin{table}[t]
  \centering
\caption{\textbf{Image RL on SD3.5-M.} DiffusionART eval GenEval peaks at 0.875 (step 300). \textbf{Bold}: best, \underline{underline}: second best.}
\label{tab:image_rl}
\begingroup
\small
\setlength{\tabcolsep}{0.6pt}
\renewcommand{\arraystretch}{1.15}
\begin{tabular*}{\linewidth}{@{\extracolsep{\fill}}lcccccccc@{}}
\toprule
\multicolumn{1}{c}{\multirow{2}{*}{\textbf{Method}}} & \multirow{2}{*}{\textbf{NFE}} & \multicolumn{5}{c}{\textbf{In-domain}$\uparrow$} & \multicolumn{2}{c}{\textbf{Out-of-domain}$\uparrow$} \\
\cmidrule(lr){3-7}\cmidrule(l){8-9}
& & {GenEval} & {OCR} & {\shortstack{Pick\\Score}} & {\shortstack{CLIP\\Score}} & {HPSv2.1} & {Aesthetic} & {\shortstack{Image\\Reward}} \\
\specialrule{\lightrulewidth}{\aboverulesep}{0pt}
\rowcolor{black!7}
\multicolumn{9}{c}{\textit{Multi-step methods}} \\
SD3.5-M & $\nfecfg{40}$ & 0.683 & 0.534 & 22.773 & 29.272 & 0.288 & 5.265 & 0.989 \\
\mbox{\hspace{2pt}+ Flow-GRPO} & 40 & 0.791 & \textbf{0.959} & \underline{23.774} & 30.463 & \textbf{0.336} & \textbf{5.918} & \textbf{1.422} \\
\mbox{\hspace{2pt}+ DiffusionNFT} & 40 & \textbf{0.913} & \underline{0.953} & 22.618 & 30.829 & 0.271 & 4.932 & 1.078 \\
\mbox{\hspace{2pt}+ DiffusionART} & 40 & 0.684 & 0.942 & 22.508 & \textbf{31.082} & 0.311 & 4.748 & 1.254 \\
\specialrule{\lightrulewidth}{\aboverulesep}{0pt}
\rowcolor{black!7}
\multicolumn{9}{c}{\textit{Few-step methods}} \\
SD3.5-M-Turbo & 4 & 0.587 & 0.284 & 22.331 & 28.145 & 0.266 & 5.275 & 0.526 \\
\mbox{\hspace{2pt}+ RTDMD} & 4 & 0.584 & 0.418 & 22.587 & 28.864 & 0.279 & 5.335 & 0.759 \\
\mbox{\hspace{2pt}+ TDM-R1} & 4 & \underline{0.823} & 0.944 & 22.047 & 29.635 & 0.274 & 5.127 & 1.005 \\
\mbox{\hspace{2pt}+ MeanFlowNFT} & 4 & 0.649 & 0.459 & 22.769 & 28.997 & 0.288 & 5.401 & 0.886 \\
\pondflowRowBackdrop
\mbox{\hspace{2pt}\textbf{+ \method{}}} & 4 & 0.767 & 0.948 & \textbf{23.885} & \underline{30.867} & \underline{0.328} & \underline{5.608} & \underline{1.346} \\
\specialrule{\heavyrulewidth}{0pt}{\belowrulesep}
\end{tabular*}
\endgroup

  \par\vspace{0.45\baselineskip}
  \begingroup
\captionsetup{type=figure}
\centering
\scalebox{\rlCurveScale}{\usebox{\rlImageCurves}}%
\begingroup
\phantomsubcaption\label{fig:image_rl_multistep_geneval}%
\phantomsubcaption\label{fig:image_rl_multistep_ocr}%
\phantomsubcaption\label{fig:image_rl_multistep_pickscore}%
\phantomsubcaption\label{fig:image_rl_multistep_multireward}%
\phantomsubcaption\label{fig:image_rl_fewstep_geneval}%
\phantomsubcaption\label{fig:image_rl_fewstep_ocr}%
\phantomsubcaption\label{fig:image_rl_fewstep_pickscore}%
\phantomsubcaption\label{fig:image_rl_fewstep_multireward}%
\endgroup
\par
\caption{\textbf{Image RL reward versus compute.} The GPU hours are measured in the same codebase and infrastructure.}
\label{fig:image_rl_training}
\endgroup

  \end{table}%
}
\newcommand{\videoRLComparison}{%
  \begin{table}[t]
  \centering
\DeclareRobustCommand{\videoRLCheckpointMark}[3]{%
  \begingroup
  \setlength{\unitlength}{#1}%
  \raisebox{\dimexpr#2-\unitlength\relax}{%
    \begin{picture}(2,2)(-1,-1)
      \linethickness{.4pt}%
      #3%
    \end{picture}}%
  \endgroup}
\DeclareRobustCommand{\videoRLNFTMark}[2]{%
  \videoRLCheckpointMark{#1}{#2}{\put(0,0){\circle{2}}}}
\DeclareRobustCommand{\videoRLARTMark}[2]{%
  \videoRLCheckpointMark{#1}{#2}{\polygon*(0,1)(.7,0)(0,-1)(-.7,0)}}
\caption{\textbf{Video RL on Wan2.1-T2V-1.3B.} \videoRLNFTMark{1.4pt}{.45ex} and \videoRLARTMark{1.7pt}{.45ex} mark the best checkpoints of DiffusionNFT and DiffusionART, respectively. \textbf{Bold}: best, \underline{underline}: second best.}
\label{tab:video_rl}
\begingroup
\small
\setlength{\tabcolsep}{.75pt}
\renewcommand{\arraystretch}{1.15}
\newcommand{\videoRLMethod}[1]{%
  \settowidth{\hangindent}{\quad +~}%
  \quad +~#1}
\begin{tabular*}{\linewidth}{@{\extracolsep{\fill}}lc@{\hspace{3.5pt}}ccccccc@{}}
\toprule
\multicolumn{1}{c}{\multirow{2}{*}{\textbf{Method}}} & \multirow{2}{*}{\textbf{NFE}} & \multirow{2}{*}{\shortstack{\textbf{GPU}\\\textbf{Hours}}} & \multicolumn{3}{c}{\textbf{VBench}$\uparrow$} & \multicolumn{3}{c}{\textbf{Test Reward}$\uparrow$} \\
\cmidrule(lr){4-6}\cmidrule(l){7-9}
& & & Total & Qual. & Sem. & MQ & TA & VQ \\
\specialrule{\lightrulewidth}{\aboverulesep}{0pt}
\rowcolor{black!7}
\multicolumn{9}{c}{\textit{Multi-step methods}} \\
Wan2.1-T2V-1.3B & $\nfecfg{50}$ & -- & 82.65 & 83.30 & 80.08 & 0.480 & \textminus{}0.821 & 0.096 \\
\videoRLMethod{ReFL} & $\nfecfg{50}$ & 329 & 82.82 & 83.46 & 80.23 & 0.398 & \underline{\textminus{}0.547} & 0.006 \\
\videoRLMethod{Flow-GRPO Fast} & $\nfecfg{50}$ & 704 & 82.83 & 83.42 & 80.50 & 0.472 & \textminus{}0.712 & 0.157 \\
\videoRLMethod{DiffusionNFT} & \multirow{2}{*}{$\nfecfg{50}$} & \multirow{2}{*}{2,682} & 77.81 & 78.17 & 76.35 & 0.243 & \textminus{}1.770 & \textminus{}0.557 \\
\videoRLMethod{DiffusionNFT\kern.35pt\videoRLNFTMark{1.1pt}{1.15ex}} & & & 82.98 & 83.37 & \underline{81.42} & 0.982 & \textminus{}0.622 & 0.209 \\
\videoRLMethod{DiffusionART} & \multirow{2}{*}{50} & \multirow{2}{*}{1,113} & 75.30 & 78.18 & 63.75 & \textbf{3.561} & \textminus{}1.187 & \underline{1.251} \\
\videoRLMethod{DiffusionART\kern.35pt\videoRLARTMark{1.3pt}{1.15ex}} & & & 81.72 & 83.11 & 76.12 & \underline{2.935} & \textminus{}0.972 & \textbf{1.411} \\
\specialrule{\lightrulewidth}{\aboverulesep}{0pt}
\rowcolor{black!7}
\multicolumn{9}{c}{\textit{Few-step methods}} \\
Wan2.1-T2V-1.3B-rCM & 4 & -- & \underline{83.70} & \underline{84.57} & 80.21 & 0.326 & \textminus{}0.638 & 0.021 \\
\videoRLMethod{MeanFlowNFT} & 4 & 1,643 & 80.20 & 79.65 & \textbf{82.38} & 0.520 & \textminus{}0.557 & 0.151 \\
\pondflowRowBackdrop
\videoRLMethod{\textbf{\method{}}} & 4 & 764 & \textbf{84.25} & \textbf{85.14} & 80.69 & 0.705 & \textbf{\textminus{}0.469} & 0.434 \\
\specialrule{\heavyrulewidth}{0pt}{\belowrulesep}
\end{tabular*}
\endgroup

  \par\vspace{0.45\baselineskip}
  \begingroup
\captionsetup{type=figure}
\centering
\scalebox{\rlCurveScale}{\usebox{\rlVideoCurves}}%
\par
\caption{\textbf{Video RL reward versus steps.} Insets (b, d) show DiffusionART from step 250. \videoRLNFTMark{1.9pt}{.45ex} and \videoRLARTMark{2.3pt}{.45ex} mark the best DiffusionNFT and DiffusionART checkpoints at step~200.}
\label{fig:video_rl_curves}
\endgroup

  \end{table}%
}

  \begin{table}[t]
  \centering
\caption{\textbf{Image RL on SD3.5-M.} DiffusionART eval GenEval peaks at 0.875 (step 300). \textbf{Bold}: best, \underline{underline}: second best.}
\label{tab:image_rl}
\begingroup
\small
\setlength{\tabcolsep}{0.6pt}
\renewcommand{\arraystretch}{1.15}
\begin{tabular*}{\linewidth}{@{\extracolsep{\fill}}lcccccccc@{}}
\toprule
\multicolumn{1}{c}{\multirow{2}{*}{\textbf{Method}}} & \multirow{2}{*}{\textbf{NFE}} & \multicolumn{5}{c}{\textbf{In-domain}$\uparrow$} & \multicolumn{2}{c}{\textbf{Out-of-domain}$\uparrow$} \\
\cmidrule(lr){3-7}\cmidrule(l){8-9}
& & {GenEval} & {OCR} & {\shortstack{Pick\\Score}} & {\shortstack{CLIP\\Score}} & {HPSv2.1} & {Aesthetic} & {\shortstack{Image\\Reward}} \\
\specialrule{\lightrulewidth}{\aboverulesep}{0pt}
\rowcolor{black!7}
\multicolumn{9}{c}{\textit{Multi-step methods}} \\
SD3.5-M & $\nfecfg{40}$ & 0.683 & 0.534 & 22.773 & 29.272 & 0.288 & 5.265 & 0.989 \\
\mbox{\hspace{2pt}+ Flow-GRPO} & 40 & 0.791 & \textbf{0.959} & \underline{23.774} & 30.463 & \textbf{0.336} & \textbf{5.918} & \textbf{1.422} \\
\mbox{\hspace{2pt}+ DiffusionNFT} & 40 & \textbf{0.913} & \underline{0.953} & 22.618 & 30.829 & 0.271 & 4.932 & 1.078 \\
\mbox{\hspace{2pt}+ DiffusionART} & 40 & 0.684 & 0.942 & 22.508 & \textbf{31.082} & 0.311 & 4.748 & 1.254 \\
\specialrule{\lightrulewidth}{\aboverulesep}{0pt}
\rowcolor{black!7}
\multicolumn{9}{c}{\textit{Few-step methods}} \\
SD3.5-M-Turbo & 4 & 0.587 & 0.284 & 22.331 & 28.145 & 0.266 & 5.275 & 0.526 \\
\mbox{\hspace{2pt}+ RTDMD} & 4 & 0.584 & 0.418 & 22.587 & 28.864 & 0.279 & 5.335 & 0.759 \\
\mbox{\hspace{2pt}+ TDM-R1} & 4 & \underline{0.823} & 0.944 & 22.047 & 29.635 & 0.274 & 5.127 & 1.005 \\
\mbox{\hspace{2pt}+ MeanFlowNFT} & 4 & 0.649 & 0.459 & 22.769 & 28.997 & 0.288 & 5.401 & 0.886 \\
\pondflowRowBackdrop
\mbox{\hspace{2pt}\textbf{+ \method{}}} & 4 & 0.767 & 0.948 & \textbf{23.885} & \underline{30.867} & \underline{0.328} & \underline{5.608} & \underline{1.346} \\
\specialrule{\heavyrulewidth}{0pt}{\belowrulesep}
\end{tabular*}
\endgroup

  \par\vspace{0.45\baselineskip}
  \begingroup
\captionsetup{type=figure}
\centering
\scalebox{\rlCurveScale}{\usebox{\rlImageCurves}}%
\begingroup
\phantomsubcaption\label{fig:image_rl_multistep_geneval}%
\phantomsubcaption\label{fig:image_rl_multistep_ocr}%
\phantomsubcaption\label{fig:image_rl_multistep_pickscore}%
\phantomsubcaption\label{fig:image_rl_multistep_multireward}%
\phantomsubcaption\label{fig:image_rl_fewstep_geneval}%
\phantomsubcaption\label{fig:image_rl_fewstep_ocr}%
\phantomsubcaption\label{fig:image_rl_fewstep_pickscore}%
\phantomsubcaption\label{fig:image_rl_fewstep_multireward}%
\endgroup
\par
\caption{\textbf{Image RL reward versus compute.} The GPU hours are measured in the same codebase and infrastructure.}
\label{fig:image_rl_training}
\endgroup

  \end{table}%

\paragraph{Methods.}
For image RL, we compare two groups of methods. The multi-step baselines include Flow-GRPO~\citep{liu2025flowgrpo}, DiffusionNFT~\citep{zheng2025diffusionnft}, and DiffusionART~\citep{wan2026diffusionart}, and start from Stable Diffusion 3.5-Medium (SD3.5-M)~\citep{stabilityai2024sd35medium}. The few-step baselines include RTDMD~\citep{huang2026rtdmd}, TDM-R1~\citep{luo2026tdmr1}, and MeanFlowNFT~\citep{huang2026meanflownft}, and share TensorArt's four-step SD3.5-M-Turbo initialization~\citep{tensorart_sd35turbo} with \method{}.

\paragraph{Rewards.}
Image RL has two settings. In single-reward optimization, we optimize GenEval~\citep{ghosh2023geneval} for compositional alignment, OCR for text rendering, or PickScore~\citep{kirstain2023pickapic} for human preference. In joint-reward optimization, we optimize GenEval, PickScore, CLIPScore~\citep{hessel2021clipscore}, and HPSv2.1~\citep{wu2023hpsv2}.

\paragraph{Training.}
All methods train generator LoRA adapters (rank $\lorarank=32$, scale $\alpha=64$) at $512\times512$.
In \method{}, both critics use the generator's starting checkpoint and LoRA initialization scheme.
Multi-step baselines train without classifier-free guidance (CFG) or KL regularization.
For MeanFlowNFT, we add a target-time embedder to supply the second time input for MeanFlow.

\paragraph{Evaluation.}
We evaluate image methods at $1024\times1024$ resolution, following the evaluation protocol of Flow-GRPO~\citep{liu2025flowgrpo} and DiffusionNFT~\citep{zheng2025diffusionnft}. \tabref{tab:image_rl} reports final checkpoints on seven metrics: GenEval~\citep{ghosh2023geneval}, OCR accuracy, PickScore~\citep{kirstain2023pickapic}, CLIPScore~\citep{hessel2021clipscore}, HPSv2.1~\citep{wu2023hpsv2}, Aesthetic Score~\citep{schuhmann2022aesthetic}, and ImageReward~\citep{xu2023imagereward}.
For each RL method, we report GenEval, OCR, and PickScore from checkpoints optimized for their respective rewards and the other four metrics from the joint-reward checkpoint.

\paragraph{Experiment analysis.}
When compared with multi-step RL methods in \tabref{tab:image_rl}, \method{} at NFE~$=4$ ranks first or second on five of the seven metrics, exceeding DiffusionNFT and DiffusionART on both out-of-domain metrics. \method{} uses 66.4\% fewer candidates per rollout batch than the multi-step RL baseline mean. Counting the samples used to train both critics, \method{} still uses 12.5\% fewer training samples per generator update (\figref{fig:image_rl_training}). \method{} leads few-step baselines in \tabref{tab:image_rl} on four of five in-domain and both out-of-domain metrics.

In \method{}'s GenEval training, 62.7\% of candidate pairs tie and 28.7\% of groups are entirely tied, leaving fewer candidates to rank and possibly explaining the GenEval gap to Flow-GRPO and DiffusionNFT in \tabref{tab:image_rl}.
We select randomly among tied candidates.
Continuous rewards such as PickScore, CLIPScore, and HPSv2.1 rarely tie and order rollouts reliably.

\begin{wraptable}{r}{0.56\linewidth}
\vspace{-0.5\baselineskip}
\centering
\caption{\textbf{Order of RL and distillation.}}
\label{tab:rl_distillation_order}
\footnotesize
\setlength{\tabcolsep}{3.5pt}
\begin{tabular}{@{}lccc@{}}
\toprule
Pipeline & NFE & PickScore & ImageReward \\
\midrule
Multi-step RL & 40 & 23.774 & 1.422 \\
Multi-step RL then distill & 4 & 22.924 {\textcolor{tableloss}{($-0.850$)}} & 1.293 {\textcolor{tableloss}{($-0.129$)}} \\
\midrule
Distill & 4 & 22.331 & 0.526 \\
Distill then few-step RL & 4 & 23.885 {\textcolor{tablegain}{($+1.554$)}} & 1.346 {\textcolor{tablegain}{($+0.820$)}} \\
\bottomrule
\end{tabular}
\vspace{-0.5\baselineskip}
\end{wraptable}
\paragraph{Distillation erodes RL gains.}
Multi-step RL in \tabref{tab:rl_distillation_order} starts from the Flow-GRPO checkpoint of \tabref{tab:image_rl}, and distillation uses DMD2~\citep{yin2024dmd2} without adversarial training.
Distilling the reinforced model to NFE~$=4$ lowers PickScore by 3.6\% and ImageReward by 9.1\%.
Reinforcing the few-step generator directly avoids this compression, raising PickScore by 7.0\% and ImageReward by 156\%, so RL after distillation avoids such loss.

\subsection{Text-to-Video Generation}
\label{sec:text_to_video_rl}
  \begin{table}[t]
  \centering
\DeclareRobustCommand{\videoRLCheckpointMark}[3]{%
  \begingroup
  \setlength{\unitlength}{#1}%
  \raisebox{\dimexpr#2-\unitlength\relax}{%
    \begin{picture}(2,2)(-1,-1)
      \linethickness{.4pt}%
      #3%
    \end{picture}}%
  \endgroup}
\DeclareRobustCommand{\videoRLNFTMark}[2]{%
  \videoRLCheckpointMark{#1}{#2}{\put(0,0){\circle{2}}}}
\DeclareRobustCommand{\videoRLARTMark}[2]{%
  \videoRLCheckpointMark{#1}{#2}{\polygon*(0,1)(.7,0)(0,-1)(-.7,0)}}
\caption{\textbf{Video RL on Wan2.1-T2V-1.3B.} \videoRLNFTMark{1.4pt}{.45ex} and \videoRLARTMark{1.7pt}{.45ex} mark the best checkpoints of DiffusionNFT and DiffusionART, respectively. \textbf{Bold}: best, \underline{underline}: second best.}
\label{tab:video_rl}
\begingroup
\small
\setlength{\tabcolsep}{.75pt}
\renewcommand{\arraystretch}{1.15}
\newcommand{\videoRLMethod}[1]{%
  \settowidth{\hangindent}{\quad +~}%
  \quad +~#1}
\begin{tabular*}{\linewidth}{@{\extracolsep{\fill}}lc@{\hspace{3.5pt}}ccccccc@{}}
\toprule
\multicolumn{1}{c}{\multirow{2}{*}{\textbf{Method}}} & \multirow{2}{*}{\textbf{NFE}} & \multirow{2}{*}{\shortstack{\textbf{GPU}\\\textbf{Hours}}} & \multicolumn{3}{c}{\textbf{VBench}$\uparrow$} & \multicolumn{3}{c}{\textbf{Test Reward}$\uparrow$} \\
\cmidrule(lr){4-6}\cmidrule(l){7-9}
& & & Total & Qual. & Sem. & MQ & TA & VQ \\
\specialrule{\lightrulewidth}{\aboverulesep}{0pt}
\rowcolor{black!7}
\multicolumn{9}{c}{\textit{Multi-step methods}} \\
Wan2.1-T2V-1.3B & $\nfecfg{50}$ & -- & 82.65 & 83.30 & 80.08 & 0.480 & \textminus{}0.821 & 0.096 \\
\videoRLMethod{ReFL} & $\nfecfg{50}$ & 329 & 82.82 & 83.46 & 80.23 & 0.398 & \underline{\textminus{}0.547} & 0.006 \\
\videoRLMethod{Flow-GRPO Fast} & $\nfecfg{50}$ & 704 & 82.83 & 83.42 & 80.50 & 0.472 & \textminus{}0.712 & 0.157 \\
\videoRLMethod{DiffusionNFT} & \multirow{2}{*}{$\nfecfg{50}$} & \multirow{2}{*}{2,682} & 77.81 & 78.17 & 76.35 & 0.243 & \textminus{}1.770 & \textminus{}0.557 \\
\videoRLMethod{DiffusionNFT\kern.35pt\videoRLNFTMark{1.1pt}{1.15ex}} & & & 82.98 & 83.37 & \underline{81.42} & 0.982 & \textminus{}0.622 & 0.209 \\
\videoRLMethod{DiffusionART} & \multirow{2}{*}{50} & \multirow{2}{*}{1,113} & 75.30 & 78.18 & 63.75 & \textbf{3.561} & \textminus{}1.187 & \underline{1.251} \\
\videoRLMethod{DiffusionART\kern.35pt\videoRLARTMark{1.3pt}{1.15ex}} & & & 81.72 & 83.11 & 76.12 & \underline{2.935} & \textminus{}0.972 & \textbf{1.411} \\
\specialrule{\lightrulewidth}{\aboverulesep}{0pt}
\rowcolor{black!7}
\multicolumn{9}{c}{\textit{Few-step methods}} \\
Wan2.1-T2V-1.3B-rCM & 4 & -- & \underline{83.70} & \underline{84.57} & 80.21 & 0.326 & \textminus{}0.638 & 0.021 \\
\videoRLMethod{MeanFlowNFT} & 4 & 1,643 & 80.20 & 79.65 & \textbf{82.38} & 0.520 & \textminus{}0.557 & 0.151 \\
\pondflowRowBackdrop
\videoRLMethod{\textbf{\method{}}} & 4 & 764 & \textbf{84.25} & \textbf{85.14} & 80.69 & 0.705 & \textbf{\textminus{}0.469} & 0.434 \\
\specialrule{\heavyrulewidth}{0pt}{\belowrulesep}
\end{tabular*}
\endgroup

  \par\vspace{0.45\baselineskip}
  \begingroup
\captionsetup{type=figure}
\centering
\scalebox{\rlCurveScale}{\usebox{\rlVideoCurves}}%
\par
\caption{\textbf{Video RL reward versus steps.} Insets (b, d) show DiffusionART from step 250. \videoRLNFTMark{1.9pt}{.45ex} and \videoRLARTMark{2.3pt}{.45ex} mark the best DiffusionNFT and DiffusionART checkpoints at step~200.}
\label{fig:video_rl_curves}
\endgroup

  \end{table}%

\paragraph{Methods.}
We compare multi-step and few-step RL on Wan2.1-T2V-1.3B~\citep{wan2025wan}. ReFL~\citep{xu2023imagereward}, Flow-GRPO Fast~\citep{liu2025flowgrpo}, DiffusionNFT~\citep{zheng2025diffusionnft}, and DiffusionART~\citep{wan2026diffusionart} share the Wan2.1-T2V-1.3B Base initialization. MeanFlowNFT~\citep{huang2026meanflownft} and \method{} share its four-step rCM~\citep{zheng2026rcm} initialization.

\begin{figure}[!t]
\centering
\input{fig/video_qualitative}
\end{figure}

\paragraph{Rewards.}
We employ VideoAlign's VideoReward~\citep{liu2025videoalign} as the reward. During training, we combine text alignment (TA) and motion quality (MQ) with a weighting ratio of $\mathrm{TA}:\mathrm{MQ} = 3:1$, reserving visual quality (VQ) as a held-out evaluation metric. MQ uses grayscale video inputs.

\paragraph{Training.}
We train generator LoRA adapters ($\lorarank=64$, $\alpha=64$) for 1,000 updates.
In \method{}, both critics use the generator's starting checkpoint and LoRA initialization scheme.
All methods train without CFG on the same 50,000 DanceGRPO~\citep{xue2025dancegrpo} prompts, and all except MeanFlowNFT train without KL regularization. Rollouts use 81 frames at $832\times480$ and 16 fps. Each method samples eight videos per prompt except ReFL, which samples one.
For MeanFlowNFT, we also add a target-time embedder to receive the second time input.

\paragraph{Evaluation.}
We evaluate all methods on VBench~\citep{huang2024vbench} and 100 prompts from VidProM~\citep{wang2024vidprom} (\tabref{tab:video_rl}). Multi-step baselines use NFE~$=\nfecfg{50}$ with CFG scale 5, except DiffusionART (NFE~$=50$, no CFG). Few-step methods use NFE~$=4$ without CFG.

\paragraph{Experiment analysis.}
Against multi-step and few-step RL, \method{} reaches the highest VBench total (84.25), using fewer GPU hours (764) than DiffusionNFT, DiffusionART, and MeanFlowNFT, and comparable hours to Flow-GRPO Fast. \figref{fig:video_qualitative} shows that our videos are more natural and less oversaturated than the baselines.

From step 200 to 1,000, DiffusionNFT's VBench total drops from 82.98 to 77.81 alongside declining test TA and combined reward. DiffusionART degrades further via reward hacking: by step 200 its videos nearly freeze (\figref{fig:video_qualitative}), and by step 1,000 frames turn oversaturated, lowering VBench total to 75.30 and test TA to \textminus{}1.187 despite inflated MQ and VQ.

MeanFlowNFT behaves differently: its curves fluctuate in \figref{fig:video_rl_curves}~(e)--(h), because the NFT RL objective on distilled models without a flow-map constraint is inefficient and unstable, and preference optimization must re-constrain the model with the flow-map loss. Such methods thus suit flow-map generators, not DMD ones. \method{} needs no flow-map loss and applies across distilled generators.

\begingroup
\setlength{\intextsep}{4pt}
\begin{wraptable}[8]{r}{0.52\linewidth}
\vspace{0.2\baselineskip}
\centering
\captionsetup{justification=centering}
\caption{\textbf{Video RL on different types of generators.} Obj.\ $=$ objective.}
\label{tab:video_rl_generator_types}
\footnotesize
\setlength{\tabcolsep}{3pt}
\begin{tabular}{@{}lccc@{}}
\toprule
Generator & Distillation Obj. & Before RL & After RL \\
\midrule
rCM & sCM + DMD & \textminus{}1.588 & \textbf{\textminus{}0.701} {\textcolor{tablegain}{($+0.887$)}} \\
AnyFlow & MeanFlow + DMD & \textminus{}0.518 & \textbf{\textminus{}0.077} {\textcolor{tablegain}{($+0.441$)}} \\
SMD & Trajectory regression & \textminus{}1.836 & \textbf{\textminus{}1.186} {\textcolor{tablegain}{($+0.650$)}} \\
\bottomrule
\end{tabular}
\vspace{-0.5\baselineskip}
\end{wraptable}
\paragraph{Extending to different generator types.}
We apply \method{} to three generators distilled from Wan2.1-T2V-1.3B.
rCM~\citep{zheng2026rcm} predicts the denoising endpoint, while AnyFlow~\citep{gu2026anyflow} learns flow maps between arbitrary timesteps.
SMD~\citep{zhang2026smd} matches teacher velocities along student rollouts.
After 1,000 updates, \method{} improves the test reward for all three generators at NFE~$=4$ (\tabref{tab:video_rl_generator_types}), confirming generality across distillation setups.\par
\endgroup

\par\noindent
\begin{minipage}[t]{0.49\linewidth}
\vspace{0pt}
\paragraph{Scaling to larger variant.}
We scale \method{} to Wan2.1-T2V-14B~\citep{wan2025wan} with weights \mbox{$\mathrm{TA}:\mathrm{MQ}:\mathrm{VQ}=7:2:1$}, training at $480\times480\times81$ and running inference at $1280\times720\times81$.
\tabref{tab:video_rl_scaling} reports pairwise \mbox{Gemini~3.8~Flash} scores under the Appendix~E template of SMD~\citep{zhang2026smd}, averaged over both presentation orders across 100 VidProM prompts.
\figref{fig:video_qualitative_14b} shows visual comparisons among Wan2.1-14B, rCM, and \method{}.
\end{minipage}\hfill
\begin{minipage}[t]{0.48\linewidth}
\vspace{0.25\baselineskip}
\centering
\captionsetup{type=table}
\caption{\textbf{Pairwise evaluation on \mbox{Wan2.1-T2V-14B}.}}
\label{tab:video_rl_scaling}
\footnotesize
\setlength{\tabcolsep}{4pt}
\renewcommand{\arraystretch}{1.08}
\begin{tabular}{@{}lcc|cc@{}}
\toprule
& \multicolumn{2}{c|}{\textbf{vs. Wan2.1-14B}} & \multicolumn{2}{c}{\textbf{vs. rCM}} \\
\cmidrule(lr){2-3}\cmidrule(l){4-5}
\multicolumn{1}{c}{Dimension} & Base & Ours & rCM & Ours \\
\midrule
\multicolumn{1}{c}{NFE} & $\nfecfg{50}$ & 4 & 4 & 4 \\
\midrule
Prompt Alignment & 2.80 & \textbf{3.05} & 3.00 & \textbf{3.03} \\
Structural Coherence & 3.29 & \textbf{3.60} & 2.92 & \textbf{3.64} \\
Temporal Coherence & 3.13 & \textbf{3.52} & 2.86 & \textbf{3.53} \\
Visual Naturalness & 3.22 & \textbf{3.63} & 2.80 & \textbf{3.71} \\
\bottomrule
\end{tabular}
\end{minipage}
\par\vspace{2pt}

\par\noindent
\begin{minipage}{\linewidth}
\centering
\captionsetup{type=figure,skip=4pt}
\includegraphics[width=0.90\linewidth]{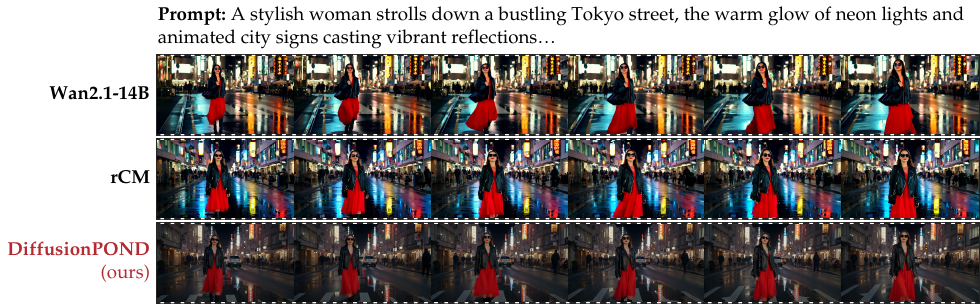}
\caption{\textbf{Qualitative video comparison on Wan2.1-T2V-14B.} Rows show Wan2.1-14B, rCM, and \method{} (top to bottom). \method{} yields more natural visuals and coherent motion than the baselines.}
\label{fig:video_qualitative_14b}

\end{minipage}\par

\vspace{-6pt}
\paragraph{Boosting with a more efficient replay strategy.}
For a $K$-step schedule $1 = t_K > \cdots > t_1 > t_0 = 0$, online replay (\secref{sec:method_implementation}) re-noises $\vx_0 \sim \pi_{\vtheta}$ to $t_j \in \{t_1,\dots,t_K\}$ via \mbox{$\vx_{t_j} = (1-t_j)\sg(\vx_0) + t_j\vz'$}, $\vz' \sim \Normal(\vzero,\mI)$, for one differentiable step in \eqref{eq:generator_surrogate}.
\emph{Last-step replay} fixes \mbox{$t_j = t_1$} ($0.25$ for $(1,0.75,0.5,0.25,0)$), whereas \emph{random-step replay} samples $t_j$ uniformly over $\{t_1,\dots,t_K\}$ at the same cost.
On Wan2.1-T2V-1.3B-rCM over 800 updates (\figref{fig:video_replay_ablation}, \tabref{tab:video_replay_ablation}, \figref{fig:video_replay_qualitative}), random-step raises VidProM100 combined ($0.023$ vs.\ \textminus{}0.555), MQ, and VQ, beating last-step's step-800 score by update~500 (\textminus{}0.546).

\par\vspace{1pt}\noindent
\begin{minipage}[b]{0.50\linewidth}
\centering
\captionsetup{type=figure,skip=2pt}
\includegraphics[width=0.98\linewidth]{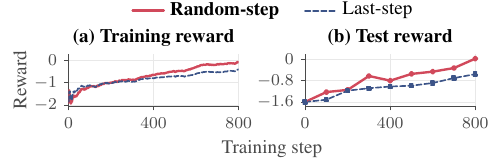}
\caption{\textbf{Last-step vs.\ random-step replay curves.}}
\label{fig:video_replay_ablation}
\end{minipage}\hfill
\begin{minipage}[b]{0.47\linewidth}
\centering
\captionsetup{type=table}
\centering
\captionsetup{justification=centering,skip=3pt}
\caption{\textbf{VidProM100 rewards at step~800.}}
\label{tab:video_replay_ablation}
\begingroup
\footnotesize
\setlength{\tabcolsep}{3.5pt}
\renewcommand{\arraystretch}{1.08}
\begin{tabular}{@{}lcccc@{}}
\toprule
\textbf{Strategy} & \textbf{Combined}$\uparrow$ & \textbf{MQ}$\uparrow$ & \textbf{TA}$\uparrow$ & \textbf{VQ}$\uparrow$ \\
\midrule
rCM (base) & \textminus{}1.588 & 0.326 & \textminus{}0.638 & 0.021 \\
+\,Last-step & \textminus{}0.555 & 0.755 & \textbf{\textminus{}0.437} & 0.427 \\
\rowcolor{linkblue!8}
\textbf{+\,Random-step} & \textbf{0.023} & \textbf{1.562} & \textminus{}0.513 & \textbf{0.578} \\
\bottomrule
\end{tabular}
\endgroup

\vspace{0.35\baselineskip}
\end{minipage}\par\vspace{2pt}\noindent
\begin{minipage}{\linewidth}
\centering
\captionsetup{type=figure,skip=2pt}
\includegraphics[width=0.90\linewidth]{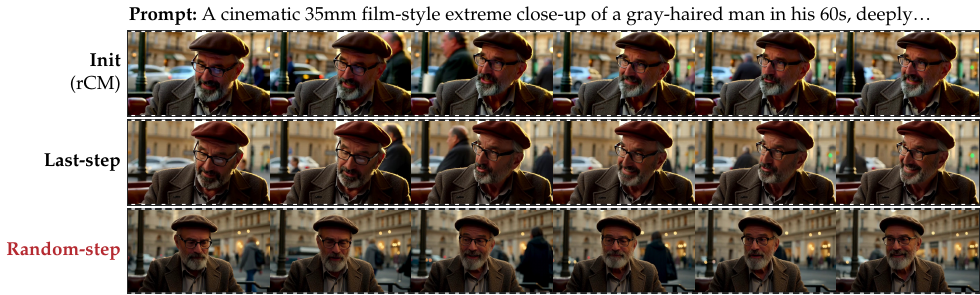}
\caption{\textbf{Replay comparison at step~800.} Random-step edits global composition beyond last-step.}
\label{fig:video_replay_qualitative}

\end{minipage}\par
\clearpage

\begingroup
\setlength{\intextsep}{4pt}
\setlength{\floatsep}{6pt}
\subsection{Large-scale Joint Audio--Video Generation}
\label{sec:joint_audio_video_generation}
\vspace{-4pt}
\noindent\begin{minipage}[t]{0.47\linewidth}
\vspace{0pt}
\paragraph{Model and reward.}
We apply \method{} to MiniMax-H3-33B~\citep{minimax2026h3} from Pika~\citep{pika2026flex} (LoRA $\lorarank=128$). With two-step rollouts on VGGSound~\citep{chen2020vggsound} and VA-Judger~\citep{huang2026vajudger} feedback, all rewards rise over 400 updates (\figref{fig:h3_training_reward}).

\vspace{0.3em}
\paragraph{Evaluation.}
We evaluate step~400 against LightX2V v1.2, HyperFlow H3 Flash, PDD~\citep{shaul2026pdd}, SMD T2VA~\citep{zhang2026smd}, FastH3 v2, and Pika on 60 community prompts we collected (seeds 0/1, $1344\times768$, 5\,s, 24\,fps, \tabref{tab:h3_results}, \figref{fig:h3_qualitative}), scoring video with VA-Judger~\citep{huang2026vajudger} (swapped-order) and audio with PAM~\citep{deshmukh2024pam} and Audiobox Aesthetics~\citep{tjandra2025aes} Production Quality (PQ).
\end{minipage}\hfill
\begin{minipage}[t]{0.50\linewidth}
\vspace{0.15\baselineskip}
\centering
\captionsetup{type=figure}
\includegraphics[width=\linewidth]{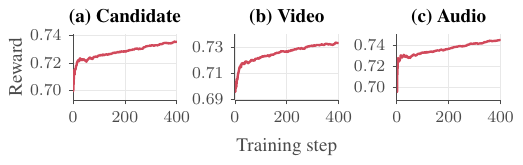}
\caption{\textbf{Training rewards on MiniMax-H3.}}
\label{fig:h3_training_reward}
\par\vspace{0.4\baselineskip}
\captionsetup{type=table}
\centering
\captionsetup{justification=centering,skip=5pt}
\caption{\textbf{System-level comparison with open-source MiniMax-H3 post-trained models.} \textbf{Bold}: best.}
\label{tab:h3_results}
\begingroup
\footnotesize
\setlength{\tabcolsep}{2.2pt}
\renewcommand{\arraystretch}{0.96}
\begin{tabular}{@{}lcccc@{}}
\toprule
\textbf{Model} & \textbf{NFE} & \textbf{Video}$\uparrow$ & \textbf{PAM}$\uparrow$ & \textbf{Audiobox PQ}$\uparrow$ \\
\midrule
LightX2V v1.2 & 4 & 0.7073 & 0.5050 & 6.4020 \\
HyperFlow H3 Flash & 6 & 0.7510 & 0.6914 & 6.6800 \\
PDD & 8 & 0.7443 & 0.7021 & 6.7523 \\
SMD T2VA & 8 & 0.7661 & 0.7109 & 6.7793 \\
FastH3 v2 & 8 & 0.7536 & 0.7173 & \textbf{6.9433} \\
\midrule
Pika & 6 & 0.7557 & 0.7421 & 6.9253 \\
\rowcolor{linkblue!8}
\mbox{\textbf{+\,\method{}}} & 6 & \textbf{0.8005} & \textbf{0.7475} & 6.9419 \\
\bottomrule
\end{tabular}
\endgroup

\end{minipage}\par
\endgroup

\par\medskip\noindent
\begin{minipage}{\linewidth}
\centering
\captionsetup{type=figure}
\includegraphics[width=.95\linewidth]{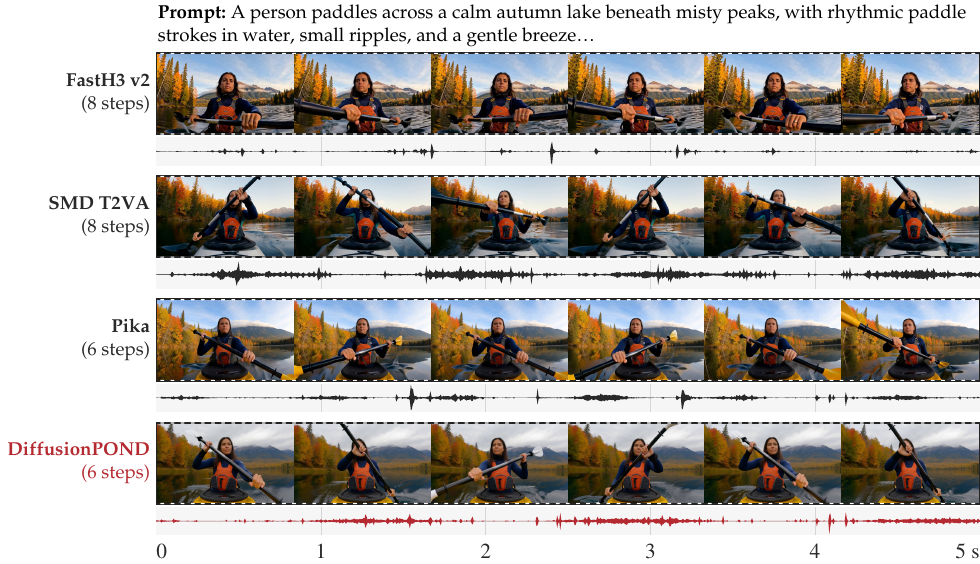}
\caption{\textbf{Qualitative audio--video comparison on \mbox{MiniMax-H3}.} Rows: FastH3~v2 (8~steps), SMD~T2VA (8~steps), Pika (6~steps), and \method{} (6~steps), with peak-normalized waveforms.}
\label{fig:h3_qualitative}

\end{minipage}\par

\subsection{Autoregressive Video Generation}
\label{sec:streaming_video_generation}

\method{} is naturally suited for autoregressive video generation. Typical pipelines such as Self Forcing~\citep{huang2025selfforcing}, Rolling Forcing~\citep{liu2026rollingforcing}, Causal Forcing~\citep{zhu2026causalforcing}, and Self Gradient Forcing~\citep{zhuang2026selfgradientforcing} comprise two stages: teacher forcing first adapts a bidirectional diffusion model into a multi-step autoregressive model (Stage 1), followed by DMD distilling a few-step generator (Stage 2).
While multi-step RL requires the correct velocity field preserved in Stage 1, this stage suffers from severe exposure bias~\citep{huang2025selfforcing}, and reducing rollout denoising steps worsens cross-chunk drift.
In contrast, Stage 2 has much less exposure bias via DMD self-rollouts and operates in few steps, making \method{} a natural fit for autoregressive video generation.

\begin{figure}[!htbp]
\centering
\includegraphics[width=\linewidth]{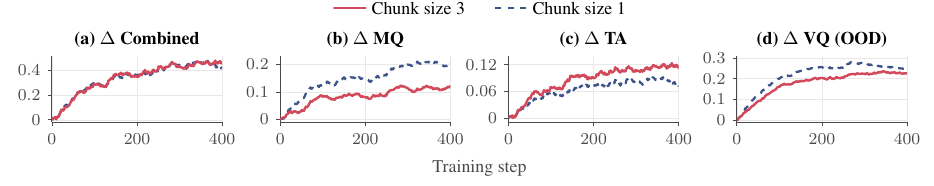}
\caption{\textbf{Training reward gains for autoregressive video RL.}}
\label{fig:causal_rl_training}
\end{figure}

Using the same setup as \secref{sec:text_to_video_rl}, we train \method{} on the Stage~2 model of Causal-rCM~\citep{zheng2026causalrcm} with chunk sizes 3 and 1. Both runs improve across the combined reward, MQ, TA, and held-out VQ (\figref{fig:causal_rl_training}), showing that \method{} directly optimizes Stage~2 causal generators and avoids the strong exposure bias in Stage~1 models.

\FloatBarrier

\subsection{Ablation Studies}
\label{sec:ablation_studies}
\begingroup
\newenvironment{ablationblock}{%
  \par\noindent
  \begin{minipage}{\linewidth}%
}{%
  \end{minipage}%
  \par\vspace{0.5\baselineskip}%
}
\newenvironment{ablationfig}{%
  \par\vspace{0.3\baselineskip}%
  \centering
  \captionsetup{type=figure}%
}{%
  \par
}

\begin{ablationblock}
\paragraph{Candidate count $N$.}
We sweep the candidate pool size $N\in\{2,4,8,16,32\}$ with $\rho=0.5$, \mbox{$\beta=0.99$}, and \mbox{Top-1/Bottom-1} selection.
Relatively large pools yield higher rewards in both modalities (\figref{fig:ocr_n_ablation}), while further scaling shows more pronounced diminishing returns at $N=32$.
\begin{ablationfig}
\includegraphics[width=\linewidth]{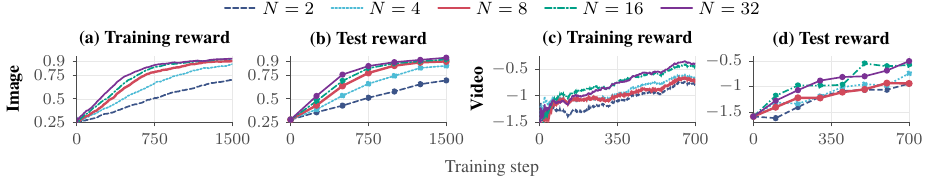}
\caption{\textbf{Candidate count $N$.}}
\label{fig:ocr_n_ablation}
\end{ablationfig}
\end{ablationblock}

\begin{ablationblock}
\paragraph{Top-$k$ and bottom-$k$ selection.}
We vary $k\in\{1,2,3\}$ on the positive or negative side, keeping the other at 1 and sampling uniformly, with $N=8$, $\rho=0.5$, and $\beta=0.99$.
While $k=2$ helps image Top-$k$ and video, $k=3$ hurts image Bottom-$k$ and video (\figref{fig:ocr_k_ablation}).
\begin{ablationfig}
\includegraphics[width=\linewidth]{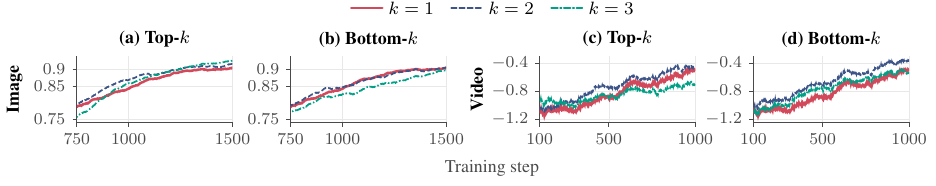}
\caption{\textbf{Top-$k$ and bottom-$k$ selection.}}
\label{fig:ocr_k_ablation}
\label{fig:video_k_ablation}
\end{ablationfig}
\end{ablationblock}

\begin{ablationblock}
\label{sec:fewer_rollout_steps}
\begin{minipage}[t]{0.44\linewidth}
\vspace{0pt}
\paragraph{Rollout even fewer steps.}
Starting from the same four-step rCM checkpoint, we compare one- and two-step training rollouts against the four-step baseline while evaluating all models at inference NFE~$=4$.
Using fewer rollout steps both accelerates training rollouts and improves test rewards at inference (\figref{fig:video_rollout_ablation}).
\end{minipage}\hfill
\begin{minipage}[t]{0.53\linewidth}
\vspace{0.3\baselineskip}
\centering
\captionsetup{type=figure}
\includegraphics[width=\linewidth]{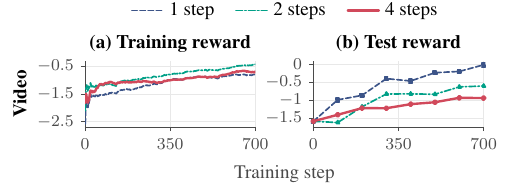}
\caption{\textbf{Rollout steps.}}
\label{fig:video_rollout_ablation}
\end{minipage}
\end{ablationblock}

\begin{ablationblock}
\begin{minipage}[t]{0.44\linewidth}
\vspace{0pt}
\paragraph{Fixed teacher anchor.}
We add a frozen-teacher DMD term toward the Wan2.1 base model (CFG scale~5, weight~0.5) on Wan2.1-1.3B.
Both runs improve stably (\figref{fig:fixed_teacher_anchor}), showing that \method{} is compatible with a pretrained teacher anchor.
However, while this anchor speeds up early progress, it saturates at a lower test reward than the evolving target, confirming a fixed teacher is unnecessary for few-step RL.
\end{minipage}\hfill
\begin{minipage}[t]{0.53\linewidth}
\vspace{0.3\baselineskip}
\centering
\captionsetup{type=figure}
\includegraphics[width=\linewidth]{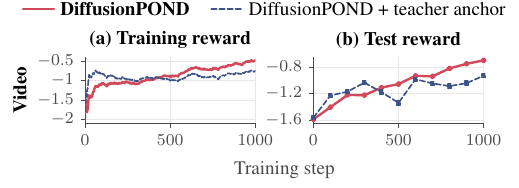}
\caption{\textbf{Fixed teacher anchor.}}
\label{fig:fixed_teacher_anchor}
\end{minipage}
\end{ablationblock}

\begin{ablationblock}
\paragraph{EMA decay $\beta$.}
Fixing $N=8$, $k=1$, and $\rho=0.5$, we compare $\beta\in\{0,0.25,0.5,0.99,1\}$ on image and $\beta\in\{0,0.5,0.99,1\}$ on video.
On-policy $\beta=0$ and small decays are unstable, $\beta=0.99$ converges fast and stably (\figref{fig:ocr_beta_ablation}), while $\beta=1$ distills from initialization and converges slower.
\begin{ablationfig}
\includegraphics[width=\linewidth]{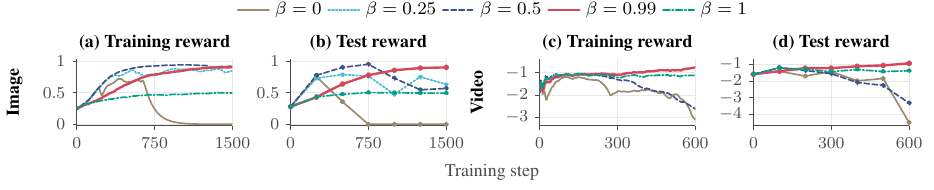}
\caption{\textbf{EMA decay $\beta$.}}
\label{fig:ocr_beta_ablation}
\end{ablationfig}
\end{ablationblock}

\begin{ablationblock}
\paragraph{Mixture weight $\rho$.}
Fixing $N=8$, $k=1$, and $\beta=0.99$, we vary $\rho$ over $\{0,0.25,0.5,0.75,1\}$ on image and $\{0,0.5,0.75,1\}$ on video.
Positive matching alone ($\rho=0$) converges slower than mixed targets, pure contrast ($\rho=1$) is fast but unstable, and intermediate $\rho$ balances the two, with $\rho=0.75$ best (\figref{fig:ocr_rho_ablation}).
\begin{ablationfig}
\includegraphics[width=\linewidth]{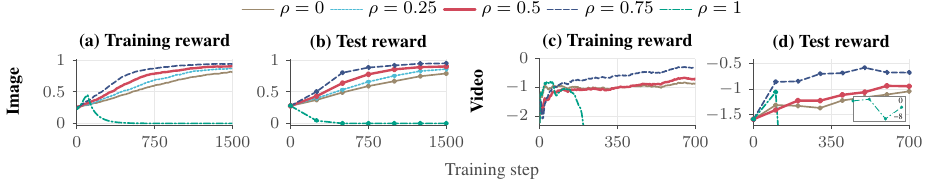}
\caption{\textbf{Mixture weight $\rho$.} Inset: full video range at $\rho=1$.}
\label{fig:ocr_rho_ablation}
\end{ablationfig}
\end{ablationblock}
\endgroup

\section{Conclusion}
\label{sec:conclusion}
We present \method{}, a native online RL framework for few-step generators that relies solely on distribution matching, eliminating pretrained teachers, reward gradients or proxies, and policy likelihoods.
Matching an online--negative rollout mixture from an EMA reference policy to high-reward targets decomposes the gradient into positive attraction and positive--negative contrast, with our ablations linking pool size, rank selection, rollout steps, mixture weight, and EMA decay to stability and reward gains.

Experiments validate \method{} across modalities, scales, and generator types.
In four-step image RL on SD3.5-M-Turbo, it improves all seven metrics and leads few-step baselines on six while avoiding the reward erosion of distilling after multi-step RL.
In video RL, it reaches a VBench score of 84.25 on Wan2.1-T2V-1.3B at NFE~$=4$ and extends to few-step generators trained with diverse distillation objectives, such as rCM, AnyFlow, and SMD.
On Wan2.1-T2V-14B, \method{} lifts test Gemini-as-a-judge scores by 20.1\% over initialization and 10.9\% over the base model.
It scales to 33B MiniMax-H3 for joint audio--video RL and directly reinforces Stage~2 autoregressive models.

We hope this work provides useful insights for few-step RL research.
Promising directions include extending our framework to broader RL tasks, scaling to larger generators, and adapting it to interactive video world models.

\bibliography{main}
\clearpage
\appendix
\appendixcontentstrue
\setcounter{tocdepth}{2}
\renewcommand{\contentsname}{Appendix Contents}
\tableofcontents
\clearpage
\section{Related Work}
\label{sec:related_work}

\subsection{Few-step Acceleration for Generative Models}
\label{sec:related_acceleration}

\paragraph{Trajectory distillation.}
Progressive distillation~\citep{salimans2022progressive} iteratively trains a student to replace two teacher steps with one. $\pi$-Flow~\citep{chen2026piflow} matches teacher velocities along student trajectories, learning a velocity policy that advances solver substeps without extra network evaluations. PDD~\citep{shaul2026pdd} predicts multiple denoising steps per network evaluation by learning mean velocities without derivative regression. PTD~\citep{feng2026ptd} fits polynomial trajectory segments using teacher guidance along student paths, discarding its curvature head at inference. SMD~\citep{zhang2026smd} combines on-policy velocity regression with a training-only proxy for within-step variation and repulsion from weaker teacher predictions.

\paragraph{Consistency and flow-map learning.}
Consistency Models~\citep{song2023consistency} map points along a denoising trajectory to a shared endpoint, supporting both distillation and standalone training. LCM~\citep{luo2023lcm} extends consistency distillation to guided latent diffusion for high-resolution synthesis. PCM~\citep{wang2024pcm} supports refinement across multiple sampling steps and extends to video generation. sCM~\citep{lu2025scm} stabilizes training with revised architectures and objectives. Shortcut Models~\citep{frans2025shortcut} condition predictions on step size to accommodate variable sampling budgets. MeanFlow~\citep{geng2025meanflow} learns average velocities through an identity relating them to instantaneous velocities. Duality Models~\citep{sun2026duality} jointly train instantaneous-velocity and flow-map heads on each sample using a shared backbone.

\paragraph{Distribution matching and GANs.}
DMD~\citep{yin2024dmd2,yin2024dmd} matches student outputs to a pretrained diffusion teacher using target and generated scores. Its improved formulation replaces paired regression with real-image adversarial supervision across multiple steps. ADD~\citep{sauer2024add} combines teacher score distillation with an adversarial loss. LADD~\citep{sauer2024ladd} uses latent diffusion features for adversarial supervision.

\paragraph{Feature-space distribution matching.}
FD-Loss~\citep{yang2026fdloss} optimizes Fr\'echet distance in frozen feature spaces, decoupling moment estimation from minibatches. Drifting Models~\citep{deng2026drifting} train one-step generators through attraction to real samples and repulsion from generated ones. W-Flow~\citep{han2026wflow} guides a one-step generator along the Wasserstein gradient flow of Sinkhorn divergence. TBSM~\citep{sun2026tbsm} derives energy-distance descent targets, attracting each generated sample toward a real sample and repelling it from an independent one.

\paragraph{Hybrid methods.}
TwinFlow~\citep{cheng2026twinflow} uses negative time and APEX~\citep{liu2026apex} uses condition shifting to construct internal generated-distribution score branches. Both integrate consistency or flow-map objectives with internal distribution-matching corrections, avoiding a separate fake-score critic. rCM~\citep{zheng2026rcm} augments continuous-time consistency with score distillation as a long-skip regularizer. AnyFlow~\citep{gu2026anyflow} unifies flow-map training, on-policy DMD, and flow-map backward simulation to support variable inference budgets. IDM~\citep{liu2026idm} couples internal DMD with EMA-based feature-moment matching. Live Avatar~\citep{huang2025liveavatar} distills a bidirectional video model into a causal few-step generator for real-time streaming avatars.

\subsection{Reinforcement Learning for Multi-step Diffusion}
\paragraph{Online reverse-pass RL.}
Extending beyond inference acceleration, DDPO~\citep{black2024ddpo} formulates the multi-step denoising chain as a sequential decision process and optimizes terminal rewards with policy gradients. DPOK~\citep{fan2023dpok} combines online policy optimization with KL regularization toward a pretrained diffusion policy. Both frameworks optimize black-box rewards through tractable stochastic transition likelihoods. Flow-GRPO~\citep{liu2025flowgrpo} extends policy gradients to flow matching through an ODE-to-SDE conversion, while DanceGRPO~\citep{xue2025dancegrpo} develops group-relative policy optimization across image and video generation. MixGRPO~\citep{li2025mixgrpo} confines stochastic sampling and GRPO updates to a localized sliding window, maintaining deterministic ODE sampling outside it.

\paragraph{Online forward-pass RL.}
DiffusionNFT~\citep{zheng2025diffusionnft} applies forward noising to reward-labeled samples to train implicit positive and negative velocity predictors, avoiding transition likelihoods and permitting black-box solvers. AWM~\citep{xue2025awm} optimizes advantage-weighted flow matching on generated samples. DGPO~\citep{luo2025dgpo} optimizes group preferences through a forward objective supporting deterministic ODE sampling. DiffusionART~\citep{wan2026diffusionart} aggregates reward--endpoint covariance into a shared prompt-level direction and regresses velocity predictions at reverse-rollout states toward guided targets, pairing this update with drift-dependent restoration and trust-region masking for stability. RVM~\citep{choi2026rvm} formulates diffusion RL directly as reward-weighted velocity matching paired with an anchor regression term, avoiding likelihood ratios while unifying velocity-based updates such as DiffusionNFT. A path-space analysis~\citep{xu2026pathspace} relates reverse-trajectory and forward-matching updates through their gradient estimators.

\paragraph{Offline diffusion RL.}
On fixed preference datasets, Diffusion-DPO~\citep{wallace2024diffusiondpo} optimizes diffusion policies using a likelihood lower bound, while FlowCPO~\citep{han2026flowcpo} trains on static pairs with a contrastive flow-matching surrogate for forward-KL alignment. In contrast, reward backpropagation optimizes fresh samples by differentiating through the sampling trajectory. ReFL~\citep{xu2023imagereward} directly backpropagates ImageReward gradients through a late denoising step, DRaFT~\citep{clark2024draft} differentiates through full or truncated sampling chains, and VADER~\citep{prabhudesai2024vader} applies reward-gradient alignment to video diffusion. However, this approach strictly requires differentiable reward models.

\subsection{Reinforcement Learning for Few-step Generators}

\paragraph{Pretrained-teacher distribution matching.}
Moving beyond multi-step RL, DMDR~\citep{jiang2025dmdr} uses reward-tilted distillation with dynamic guidance and re-noising before joint DMD and RL. RTDMD~\citep{huang2026rtdmd} decomposes matching a reward-tilted teacher into distribution matching and reward maximization. TDM-R1~\citep{luo2026tdmr1} combines surrogate-guided generator updates with distribution-level reverse-KL regularization to a pretrained teacher. DIDR~\citep{wu2026didr} applies integral KL to compare time-indexed noisy marginals of a reward-tilted clean target. RMMD~\citep{jacq2026rmmd} integrates reward optimization with moment-matching distillation. DOLLAR~\citep{ding2024dollar} combines variational score and consistency distillation with latent reward optimization for video.

\paragraph{Backpropagation through reward or its proxy.}
DMDR~\citep{jiang2025dmdr} backpropagates rewards using ReFL~\citep{xu2023imagereward} in its default configuration. RTDMD~\citep{huang2026rtdmd} differentiates rewards through the last sampling step, while DIDR~\citep{wu2026didr} estimates reward gradients through a short differentiable denoising chain of the frozen reference. LaSRO~\citep{jia2025lasro} learns a differentiable latent-space surrogate for black-box rewards to optimize one- and two-step generators. TDM-R1~\citep{luo2026tdmr1} parameterizes surrogate guidance through denoising predictions and combines it with an EMA of the surrogate model as the reference, a dependence distinct from the CFG scale. RG-LCD~\citep{li2024rglcd} incorporates reward feedback into latent consistency distillation, while T2V-Turbo~\citep{li2024t2vturbo} combines video consistency distillation with mixed image and video reward feedback.

\paragraph{Likelihood and policy-ratio optimization.}
RLCM~\citep{oertell2024rlcm} applies policy gradients to consistency models whose predictions define Gaussian transition means. PSO~\citep{miao2024pso} optimizes timestep-distilled models via relative trajectory likelihoods, including with online reward-ranked samples. RTDMD~\citep{huang2026rtdmd} applies SubGRPO to stochastic sampling steps alongside teacher matching and reward backpropagation. FestDPO~\citep{lee2026festdpo} estimates sample densities to approximate DPO likelihood terms. DMDR~\citep{jiang2025dmdr} also supports DPO and GRPO beyond its default ReFL configuration.

\paragraph{Forward-pass RL with flow-map constraints.}
MeanFlowNFT~\citep{huang2026meanflownft} adapts DiffusionNFT to flow-map generators using the MeanFlow identity. FewStepRL~\citep{lin2026fewsteprl} unifies adaptations of multi-step RL objectives to few-step generators via a shared loss decomposition.

\subsection{Best-of-\texorpdfstring{$N$}{N} Distillation for Language Models}
The shared role of reward ranking in defining a distillation target culminates in Best-of-$N$ distillation, transferring selection among $N$ responses into a language model to reduce sampling costs. BOND~\citep{sessa2024bond} combines forward and reverse KL objectives to match this target, while iterative J-BOND updates it through an EMA anchor. BoNBoN~\citep{gui2024bonbon} instead pairs supervised learning on winning responses with contrastive training on best- and worst-of-$N$ pairs.

\section{Experiment Details}
\label{sec:experiment_details}

\subsection{Text-to-Image Generation}
\label{sec:implementation_details}

\paragraph{Training.}
All image RL methods train generator LoRA adapters ($\lorarank=32$, $\alpha=64$) at $512\times512$ resolution with AdamW, gradient clipping at $1.0$, and CFG disabled (\tabref{tab:image_training_settings}). Multi-step baselines start from SD3.5-M with 10-step rollouts, whereas few-step methods start from the four-step SD3.5-M-Turbo checkpoint with four-step rollouts. All baselines train for 1,000 updates with group size $N=24$ (except DiffusionNFT on OCR and PickScore), while \method{} uses $N=8$, $\rho=0.5$, and $\beta=0.99$ over 5,000 updates.

\begin{table*}[t]
\centering
\footnotesize
\setlength{\tabcolsep}{0pt}
\renewcommand{\arraystretch}{1.14}
\caption{\textbf{Training settings for text-to-image RL.} $^\dagger$DiffusionNFT uses $(48,24)$ for prompts/$N$ on GenEval and Multi-reward, $(64,16)$ on OCR, and $(64,18)$ on PickScore. $^\ddagger$AC-DMD teacher weight (GRPO KL is $0$).}\label{tab:image_training_settings}
\begin{tabular*}{\linewidth}{@{\extracolsep{\fill}}cccccccc@{}}
\toprule
\multirow{2.4}{*}{\textbf{Parameter}} & \multicolumn{3}{c}{\textbf{Multi-step RL}} & \multicolumn{4}{c}{\textbf{Few-step RL}} \\
\cmidrule(lr){2-4}\cmidrule(l){5-8}
 & \textbf{\shortstack{Flow-\\GRPO}} & \textbf{DiffusionNFT} & \textbf{DiffusionART} & \textbf{RTDMD} & \textbf{TDM-R1} & \textbf{MeanFlowNFT} & \textbf{\method{}} \\
\midrule
\textbf{Setting} & \multicolumn{3}{c}{\textbf{Reward}} & \multicolumn{4}{c}{\textbf{Prompt source}} \\
\cmidrule(r){1-1}\cmidrule(lr){2-4}\cmidrule(l){5-8}
\multirow{3}{*}{Single-reward} & \multicolumn{3}{c}{GenEval} & \multicolumn{4}{c}{Flow-GRPO GenEval split} \\
 & \multicolumn{3}{c}{OCR} & \multicolumn{4}{c}{Flow-GRPO OCR split} \\
 & \multicolumn{3}{c}{PickScore} & \multicolumn{4}{c}{Pick-a-Pic~\citep{kirstain2023pickapic}} \\
\addlinespace[2pt]
Multi-reward & \multicolumn{3}{c}{GenEval, PickScore, CLIPScore, HPSv2.1} & \multicolumn{4}{c}{Flow-GRPO GenEval split} \\
\midrule
Rollout size & \multicolumn{7}{c}{$512\times512$} \\
LoRA $(\lorarank,\alpha)$ & \multicolumn{7}{c}{$(32,64)$} \\
Optimizer & \multicolumn{7}{c}{AdamW} \\
Gradient clip & \multicolumn{7}{c}{$1.0$} \\
CFG & \multicolumn{7}{c}{Off} \\
\addlinespace[3pt]
Initialization & \multicolumn{3}{c}{SD3.5-M} & \multicolumn{4}{c}{SD3.5-M-Turbo} \\
Rollout sampler & SDE & DPM2 & Euler & CPS & Renoise & Flow map & Renoise \\
Rollout steps & 10 & 10 & 10 & 4 & 4 & 4 & 4 \\
Update budget & \multicolumn{6}{c}{1,000} & 5,000 \\
Prompts / batch & 48 & 48\,/\,64$^\dagger$ & 48 & 48 & 48 & 48 & 48 \\
Group size $N$ & 24 & 24$^\dagger$ & 24 & 24 & 24 & 24 & 8 \\
Generator LR & $3\times10^{-4}$ & $3\times10^{-4}$ & $3\times10^{-4}$ & $3\times10^{-6}$ & $2.5\times10^{-5}$ & $3\times10^{-6}$ & $1\times10^{-4}$ \\
Critic LR & -- & -- & -- & $3\times10^{-5}$ & $1\times10^{-4}$ & -- & $1\times10^{-4}$ \\
AdamW $(\beta_1,\beta_2)$ & $(0.9,0.999)$ & $(0.9,0.999)$ & $(0.9,0.999)$ & $(0.9,0.999)$ & $(0,0.999)$ & $(0.9,0.999)$ & $(0.9,0.99)$ \\
Weight decay & $10^{-4}$ & $10^{-4}$ & $10^{-4}$ & $10^{-4}$ & $10^{-4}$ & $10^{-4}$ & $0$ \\
KL coefficient & $0$ & $0$ & $0$ & $10^{-3}$\textsuperscript{$\ddagger$} & $10^{-3}$ & $10^{-4}$ & $0$ \\
$(\rho,\beta)$ & -- & -- & -- & -- & -- & -- & $(0.5,0.99)$ \\
\bottomrule
\end{tabular*}
\end{table*}

\paragraph{Evaluation.}
All models in \tabref{tab:image_rl} are evaluated at $1024\times1024$ resolution with deterministic paired seeds $42+i$ for global prompt index $i$. Pretrained SD3.5-M and SD3.5-M-Turbo use their released weights. All RL baselines are evaluated at update 1,000 and \method{} at update 5,000, using EMA checkpoints for Flow-GRPO, DiffusionNFT, RTDMD, TDM-R1, MeanFlowNFT, and \method{}, and online weights for DiffusionART.

For inference sampling, pretrained SD3.5-M uses 40-step Euler sampling with CFG scale $4.5$ (NFE~$=\nfecfg{40}$). Multi-step RL checkpoints use 40-step sampling without CFG (NFE~$=40$). Few-step checkpoints use four-step sampling without CFG (NFE~$=4$) under each method's native schedule, namely CPS with noise level $0.9$ for RTDMD, the two-time flow-map sampler for MeanFlowNFT, and four-step renoise sampling for SD3.5-M-Turbo, TDM-R1, and \method{}.

Each metric in \tabref{tab:image_rl} corresponds to a fixed checkpoint and test split. GenEval is evaluated from the GenEval-trained checkpoint on 2,212 images (553 test prompts with four seeds each), reporting unweighted macro-averaged accuracy across the six GenEval categories. OCR accuracy is evaluated from the OCR-trained checkpoint on the 1,018-prompt OCR test split, and PickScore is evaluated from the PickScore-trained checkpoint. CLIPScore, HPSv2.1, Aesthetic Score, and ImageReward are scored on the 2,212 images generated by the joint-reward checkpoint on the GenEval test split, while pretrained SD3.5-M and SD3.5-M-Turbo share their 2,212 GenEval-split images across GenEval and these metrics.

\subsection{Text-to-Video Generation}
\label{sec:video_experiment_details}

\begin{figure*}[t]
\centering
\includegraphics[width=\linewidth]{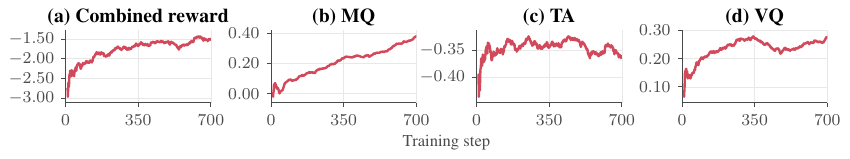}
\caption{\textbf{Training rewards on Wan2.1-T2V-14B.} The curves show fixed-normalized rewards from the online policy over updates 10--700 with debiased EMA smoothing at decay 0.99.}
\label{fig:video_rl_scaling_curves}
\end{figure*}

\paragraph{Training.}
\tabref{tab:video_training_settings,tab:scaling_training_settings} summarize the training hyperparameters for the Wan2.1-T2V-1.3B comparison and the Wan2.1-T2V-14B scaling run. On Wan2.1-T2V-1.3B, all six methods optimize LoRA adapters ($\lorarank=64$, $\alpha=64$) on 50,000 DanceGRPO~\citep{xue2025dancegrpo} prompts using 32 prompts per batch, AdamW with learning rate $1\times10^{-4}$ and $(\beta_1,\beta_2)=(0.9,0.99)$, zero weight decay, and 1,000 updates without CFG. For the Wan2.1-T2V-14B scaling run, \method{} trains with two-step rollouts at $480\times480$ over 81 frames under VideoReward~\citep{liu2025videoalign} weights $\mathrm{TA}:\mathrm{MQ}:\mathrm{VQ}=7:2:1$ (\figref{fig:video_rl_scaling_curves}).

\begin{table*}[t]
\centering
\footnotesize
\setlength{\tabcolsep}{0pt}
\renewcommand{\arraystretch}{1.12}
\caption{\textbf{Training settings for text-to-video RL on Wan2.1-T2V-1.3B.}}\label{tab:video_training_settings}
\begin{tabular*}{\linewidth}{@{\extracolsep{\fill}}ccccccc@{}}
\toprule
\multirow{2.4}{*}{\textbf{Parameter}} & \multicolumn{4}{c}{\textbf{Multi-step RL}} & \multicolumn{2}{c}{\textbf{Few-step RL}} \\
\cmidrule(lr){2-5}\cmidrule(l){6-7}
 & \textbf{ReFL} & \textbf{\shortstack{Flow-GRPO\\Fast}} & \textbf{DiffusionNFT} & \textbf{DiffusionART} & \textbf{MeanFlowNFT} & \textbf{\method{}} \\
\midrule
Prompt source & \multicolumn{6}{c}{DanceGRPO~\citep{xue2025dancegrpo} (50,000 prompts)} \\
Rollout size & \multicolumn{6}{c}{$832\times480$, 81 frames at 16 fps} \\
Reward model & \multicolumn{6}{c}{VideoReward~\citep{liu2025videoalign}} \\
$\mathrm{TA}:\mathrm{MQ}:\mathrm{VQ}$ & \multicolumn{6}{c}{$3:1:0$} \\
LoRA $(\lorarank,\alpha)$ & \multicolumn{6}{c}{$(64,64)$} \\
Prompts / batch & \multicolumn{6}{c}{32} \\
Optimizer & \multicolumn{6}{c}{AdamW} \\
AdamW $(\beta_1,\beta_2)$ & \multicolumn{6}{c}{$(0.9,0.99)$} \\
Weight decay & \multicolumn{6}{c}{$0$} \\
Gradient clip & \multicolumn{6}{c}{$1.0$} \\
Update budget & \multicolumn{6}{c}{1,000} \\
CFG & \multicolumn{6}{c}{Off} \\
\addlinespace[3pt]
Initialization & \multicolumn{4}{c}{Wan2.1-T2V-1.3B} & \multicolumn{2}{c}{Wan2.1-T2V-1.3B-rCM} \\
Rollout sampler & Euler & SDE & Euler & Euler & Flow map & Renoise \\
Rollout steps & 16 & 16 & 16 & 16 & 4 & 4 \\
Group size $N$ & 1 & 8 & 8 & 8 & 8 & 8 \\
Generator LR & \multicolumn{6}{c}{$1\times10^{-4}$} \\
Critic LR & -- & -- & -- & -- & -- & $1\times10^{-4}$ \\
KL coefficient & -- & $0$ & $0$ & $0$ & $10^{-4}$ & $0$ \\
$(\rho,\beta)$ & -- & -- & -- & -- & -- & $(0.5,0.99)$ \\
\bottomrule
\end{tabular*}
\end{table*}

\begin{table}[!htbp]
\centering
\footnotesize
\renewcommand{\arraystretch}{1.12}
\caption{\textbf{Training settings on Wan2.1-T2V-14B.}}\label{tab:scaling_training_settings}
\begin{tabular}{cc}
\toprule
\textbf{Parameter} & \textbf{\method{}} \\
\midrule
Prompt source & DanceGRPO~\citep{xue2025dancegrpo} (50,000 prompts) \\
Rollout size & $480\times480$, 81 frames at 16 fps \\
Reward model & VideoReward~\citep{liu2025videoalign} \\
$\mathrm{TA}:\mathrm{MQ}:\mathrm{VQ}$ & $7:2:1$ \\
LoRA $(\lorarank,\alpha)$ & $(64,64)$ \\
Prompts / batch & 32 \\
Optimizer & AdamW \\
AdamW $(\beta_1,\beta_2)$ & $(0.9,0.99)$ \\
Weight decay & $0$ \\
Gradient clip & $1.0$ \\
Update budget & 700 \\
CFG & Off \\
\addlinespace[3pt]
Initialization & Wan2.1-T2V-14B-rCM \\
Rollout sampler & Renoise \\
Rollout steps & 2 \\
Group size $N$ & 8 \\
Generator LR & $1\times10^{-4}$ \\
Critic LR & $1\times10^{-4}$ \\
KL coefficient & $0$ \\
$(\rho,\beta)$ & $(0.5,0.99)$ \\
\bottomrule
\end{tabular}
\end{table}

\paragraph{VBench evaluation.}
All models in \tabref{tab:video_rl} are evaluated at $832\times480$ resolution with 81 frames at 16\,fps on all 944 VBench~\citep{huang2024vbench} prompts. Following rCM~\citep{zheng2026rcm}, we use enhanced (augmented) prompts for video generation with five fixed seeds ($0$--$4$) per prompt, yielding 4,720 videos per checkpoint, and score against the standard VBench prompts and dimensions. Pretrained Wan2.1-T2V-1.3B and Wan2.1-T2V-1.3B-rCM use their released weights. All RL methods are evaluated with online weights at 1,000 updates, along with the step-200 checkpoints of DiffusionNFT and DiffusionART marked in \tabref{tab:video_rl}. For inference sampling, Wan2.1-T2V-1.3B, ReFL, Flow-GRPO Fast, and DiffusionNFT use 50-step Euler sampling with shift $5$ and CFG scale $5$ (NFE~$=\nfecfg{50}$), while DiffusionART uses 50-step Euler sampling with shift $5$ without CFG (NFE~$=50$). MeanFlowNFT uses its native four-step flow-map sampler with shift $5$ without CFG (NFE~$=4$), whereas Wan2.1-T2V-1.3B-rCM and \method{} use four-step stochastic rCM sampling without CFG (NFE~$=4$).

\paragraph{VidProM100 test set evaluation.}
We evaluate the same checkpoints (pretrained bases, 1,000-update online checkpoints for all RL methods, and step-200 checkpoints for DiffusionNFT and DiffusionART) on 100 fixed test prompts from VidProM~\citep{wang2024vidprom} using the original prompts without augmentation. Each checkpoint generates one $832\times480$, 81-frame video per prompt at 16\,fps with deterministic seed $312+i$ for zero-based prompt index $i$, following the same inference sampler, step count, shift, and CFG schedule as in VBench. We report the fixed-normalized MQ, TA, and VQ scores from VideoReward~\citep{liu2025videoalign} averaged over all 100 prompts.

\paragraph{Gemini-as-a-judge pairwise evaluation.}
On Wan2.1-T2V-14B (\tabref{tab:video_rl_scaling}), we evaluate the step-700 online checkpoint of \method{} (NFE~$=4$) against pretrained Wan2.1-T2V-14B (NFE~$=\nfecfg{50}$) and Wan2.1-T2V-14B-rCM (NFE~$=4$) on 100 VidProM~\citep{wang2024vidprom} prompts, generating 81-frame videos at $1280\times720$ resolution and 16\,fps. \mbox{Gemini~3.8~Flash} scores each pair across both presentation orders using the evaluation template in Appendix~E of SMD~\citep{zhang2026smd}.

\subsection{Joint Audio--Video Generation}
\label{sec:h3_experiment_details}

\paragraph{Training.}
\tabref{tab:h3_training_settings} gives the settings for the run shown in \figref{fig:h3_training_reward}.

\paragraph{Evaluation.}
We evaluate LightX2V~v1.2 (4~steps), HyperFlow~H3~Flash (6~steps), PDD~\citep{shaul2026pdd} (8~steps), SMD~T2VA~\citep{zhang2026smd} (8~steps), FastH3~v2 (8~steps), Pika (6~steps), and our step-400 checkpoint (Pika's 6-step official schedule) on 60 prompts we collected from community usage with seeds~0 and~1 (120 samples per model), generating 5\,s clips at $1344\times768$ resolution and 24\,fps. For video evaluation, VA-Judger~\citep{huang2026vajudger} runs in batch-invariant mode, averages scores across swapped pair orderings, and normalizes scores to $[0,1]$. For audio evaluation, we report \mbox{PAM}~\citep{deshmukh2024pam} and the Production Quality (PQ) metric from \mbox{Audiobox Aesthetics}~\citep{tjandra2025aes}.

\begin{table}[!htbp]
\centering
\footnotesize
\renewcommand{\arraystretch}{1.12}
\caption{\textbf{Training settings on MiniMax-H3.}}\label{tab:h3_training_settings}
\begin{tabular}{cc}
\toprule
\textbf{Parameter} & \textbf{\method{}} \\
\midrule
Prompt source & VGGSound~\citep{chen2020vggsound} (1,000 prompts) \\
Rollout size & $832\times480$, 124 frames at 24 fps \\
Reward model & VA-Judger~\citep{huang2026vajudger} \\
LoRA $(\lorarank,\alpha)$ & $(128,128)$ \\
Prompts / batch & 32 \\
Optimizer & AdamW \\
AdamW $(\beta_1,\beta_2)$ & $(0.9,0.99)$ \\
Weight decay & $0$ \\
Gradient clip & $1.0$ \\
Update budget & 400 \\
CFG & Off \\
\addlinespace[3pt]
Initialization & Pika~\citep{pika2026flex} \\
Rollout sampler & Renoise \\
Rollout steps & 2 \\
Group size $N$ & 4 \\
Generator LR & $1\times10^{-4}$ \\
Critic LR & $1\times10^{-4}$ \\
KL coefficient & $0$ \\
$(\rho,\beta)$ & $(0.5,0.98)$ \\
\bottomrule
\end{tabular}
\end{table}

\subsection{Autoregressive Video Generation}
\label{sec:causal_experiment_details}

\paragraph{Training.}
\tabref{tab:causal_training_settings} summarizes the training settings for the two autoregressive video RL runs in \figref{fig:causal_rl_training}. Both runs start from four-step Stage~2 self-forcing DMD~\citep{huang2025selfforcing} checkpoints of Causal-rCM~\citep{zheng2026causalrcm} built on Wan2.1-T2V-1.3B~\citep{wan2025wan}, using sCM initialization for chunk size 3 and dCM initialization for chunk size 1 (measured in latent frames). Both follow the bidirectional Wan2.1-T2V-1.3B video RL protocol (\tabref{tab:video_training_settings}) with independent bidirectional Wan score-critic LoRAs and four-step chunkwise rollouts over 400 updates.

{\footnotesize
\renewcommand{\arraystretch}{1.12}
\setlength{\LTcapwidth}{\linewidth}
\begin{longtable}{ccc}
\caption{\textbf{Training settings for autoregressive video RL on Causal-rCM.}}\label{tab:causal_training_settings}\\
\toprule
\textbf{Parameter} & \textbf{Chunk size 3} & \textbf{Chunk size 1} \\
\midrule
\endfirsthead
\caption[]{\textbf{Training settings for autoregressive video RL on Causal-rCM (continued).}}\\
\toprule
\textbf{Parameter} & \textbf{Chunk size 3} & \textbf{Chunk size 1} \\
\midrule
\endhead
\bottomrule
\endfoot
\bottomrule
\endlastfoot
Prompt source & \multicolumn{2}{c}{DanceGRPO~\citep{xue2025dancegrpo} (50,000 prompts)} \\
Rollout size & \multicolumn{2}{c}{$832\times480$, 81 frames at 16 fps} \\
Reward model & \multicolumn{2}{c}{VideoReward~\citep{liu2025videoalign}} \\
$\mathrm{TA}:\mathrm{MQ}:\mathrm{VQ}$ & \multicolumn{2}{c}{$3:1:0$} \\
LoRA $(\lorarank,\alpha)$ & \multicolumn{2}{c}{$(64,64)$} \\
Prompts / batch & \multicolumn{2}{c}{32} \\
Optimizer & \multicolumn{2}{c}{AdamW} \\
AdamW $(\beta_1,\beta_2)$ & \multicolumn{2}{c}{$(0.9,0.99)$} \\
Weight decay & \multicolumn{2}{c}{$0$} \\
Gradient clip & \multicolumn{2}{c}{$1.0$} \\
Update budget & \multicolumn{2}{c}{400} \\
CFG & \multicolumn{2}{c}{Off} \\[3pt]
Initialization & Causal-rCM (sCM + SF-DMD) & Causal-rCM (dCM + SF-DMD) \\
Chunk size (latent frames) & 3 & 1 \\
Rollout sampler & \multicolumn{2}{c}{Renoise} \\
Rollout steps & \multicolumn{2}{c}{4} \\
Group size $N$ & \multicolumn{2}{c}{8} \\
Generator LR & \multicolumn{2}{c}{$1\times10^{-4}$} \\
Critic LR & \multicolumn{2}{c}{$1\times10^{-4}$} \\
KL coefficient & \multicolumn{2}{c}{$0$} \\
$(\rho,\beta)$ & \multicolumn{2}{c}{$(0.5,0.99)$} \\
\end{longtable}}

\FloatBarrier

\subsection{Diversity Analysis}
\label{sec:diversity_analysis}

\paragraph{Protocol.}
We compare the Wan2.1-T2V-1.3B-rCM initialization with the step-1,000 online checkpoint of \method{} ($N=8$, $\rho=0.5$, $\beta=0.99$) on the 100 VidProM~\citep{wang2024vidprom} prompts, generating eight videos per prompt under matched seeds and the same four-step sampler (28 within-prompt pairs per prompt). We average pairwise distances within each prompt, weight all 100 prompts equally, and compute paired 95\% percentile CIs for relative changes via 10,000 prompt-level bootstrap replicates.

\paragraph{Metrics.}
For appearance and semantics, we average CLS tokens from DINOv2-L~\citep{oquab2023dinov2} and visual embeddings from CLIP-L/14~\citep{radford2021clip} over 16 evenly spaced center-cropped frames and compute cosine distance. For motion, we extract RAFT~\citep{teed2020raft} optical flow over $1/8$\,s intervals at 16 evenly spaced timestamps and average Hellinger distances between magnitude-weighted eight-bin histograms of undirected orientation \citep[HOOF,][]{chaudhry2009hoof}. For spatiotemporal diversity, a frozen V-JEPA~2.1~\citep{murlabadia2026vjepa21} ViT-L/16 encoder (\mbox{$384\times384$}) processes two stride-four 16-frame views (starting at frames~0 and~20), spatially pooled at eight temporal positions per view, using cosine distance on the view-and-time average (pooled) and concatenation (ordered).

\begin{table}[!ht]
\centering
\small
\renewcommand{\arraystretch}{1.12}
\setlength{\tabcolsep}{7pt}
\caption{\textbf{Within-prompt seed diversity on VidProM.} Mean pairwise distances across 100 prompts (8 seeds each), relative changes against the rCM initialization, and paired 95\% bootstrap CIs (10,000 replicates).}
\label{tab:video_seed_diversity}
\begin{tabular}{@{}lcccc@{}}
\toprule
\textbf{Metric} & \textbf{rCM init.} & \textbf{\method{}} & \textbf{Change (\%)} & \textbf{95\% CI (\%)} \\
\midrule
DINOv2-L & 0.3048 & 0.2814 & \textminus{}7.67 & [\textminus{}11.84, \textminus{}3.59] \\
CLIP-L/14 & 0.1226 & 0.1241 & $+$1.29 & [\textminus{}4.10, $+$7.68] \\
RAFT/HOOF & 0.4290 & 0.4234 & \textminus{}1.32 & [\textminus{}3.25, $+$0.40] \\
V-JEPA~2.1 (pooled) & 0.0637 & 0.0605 & \textminus{}4.91 & [\textminus{}9.62, \textminus{}0.56] \\
V-JEPA~2.1 (ordered) & 0.0910 & 0.0874 & \textminus{}3.96 & [\textminus{}7.19, \textminus{}0.84] \\
\bottomrule
\end{tabular}
\end{table}

\begin{figure}[!ht]
\centering
\includegraphics[width=\linewidth]{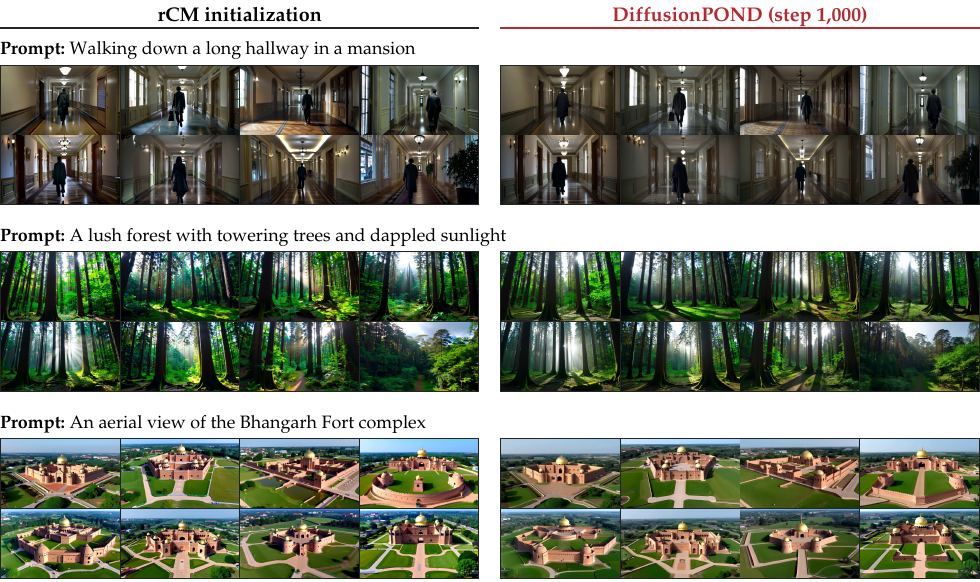}
\caption{\textbf{Matched-seed diversity on three VidProM prompts.} rCM initialization (left) vs.\ \method{} at 1,000 updates (right) across eight matched seeds in corresponding $2\times4$ positions (midpoint frame, 2.5\,s).}
\label{fig:video_diversity_seed_grid}
\end{figure}

\paragraph{Results.}
In \tabref{tab:video_seed_diversity}, \method{} avoids mode collapse after 1,000 updates. CLIP-L/14 ($+1.29\%$) and RAFT/HOOF (\textminus{}1.32\%) show no significant change (95\% CIs span zero), while DINOv2-L (\textminus{}7.67\%) and V-JEPA~2.1 (\textminus{}4.91\% pooled, \textminus{}3.96\% ordered) decrease modestly. \figref{fig:video_diversity_seed_grid} shows that matched seeds preserve diverse layouts, viewpoints, and lighting with cleaner visuals.

\clearpage
\section{Additional Qualitative Comparisons}
\label{sec:additional_results}

\subsection{Text-to-Video Generation on Wan2.1-T2V-1.3B}
\label{sec:additional_wan13b}
\figrangeref{fig:video_additional_01}{fig:video_additional_02} compare eight Wan2.1-T2V-1.3B models on four additional prompts (seed 42), showing six frames per row at one-second intervals. DiffusionNFT and DiffusionART use 200-update checkpoints, while the other trained models use 1,000 updates.

\newcommand{\additionalcomparisonfile}{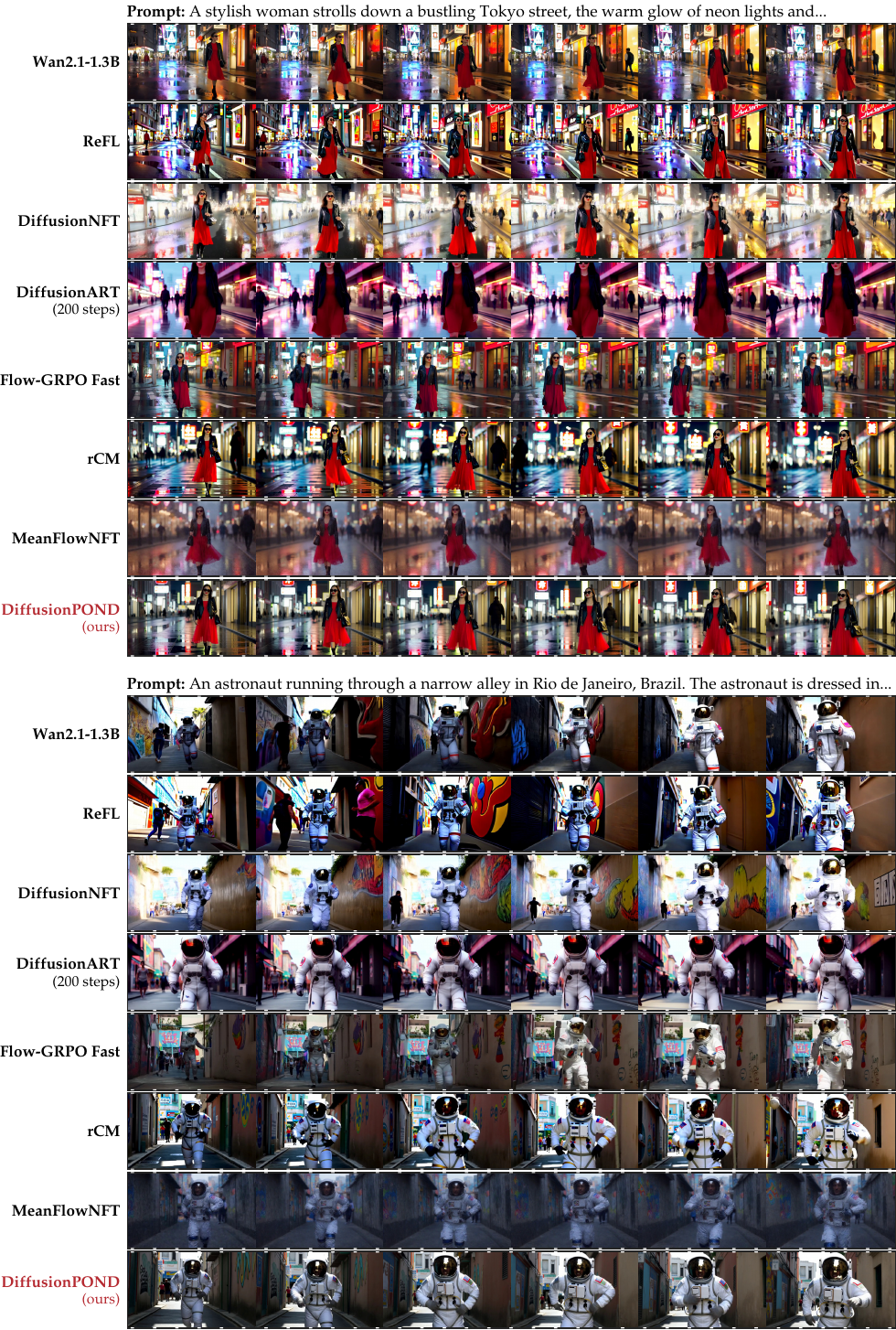}
\newsavebox{\additionalcomparisoncaption}
\newlength{\additionalcomparisonheight}
\newcommand{\additionalcomparisonpage}[3]{%
  \par
  \begingroup
  \captionsetup{hypcap=false,position=bottom}%
  \setlength{\parskip}{0pt}%
  \setlength{\belowcaptionskip}{0pt}%
  \setbox\additionalcomparisoncaption=\vbox{%
    \hsize=\textwidth
    \captionof{figure}{\textbf{Additional Wan2.1-T2V-1.3B comparisons.} #2}%
    \label{#3}%
  }%
  \setlength{\additionalcomparisonheight}{%
    \dimexpr\textheight-\pagetotal-\pagedepth
    -\ht\additionalcomparisoncaption-\dp\additionalcomparisoncaption-0.5pt\relax}%
  \ifdim\pagetotal>0pt
    \addtolength{\additionalcomparisonheight}{-6pt}%
    \vskip6pt
  \fi
  \nointerlineskip
  \vbox{%
    \hbox to \textwidth{\hfil
      \includegraphics[page=#1,width=\textwidth,height=\additionalcomparisonheight,keepaspectratio]{\additionalcomparisonfile}%
      \hfil}%
    \nointerlineskip
    \box\additionalcomparisoncaption
  }%
  \endgroup
}
\additionalcomparisonpage{1}{Tokyo street (top) and Rio astronaut (bottom).}{fig:video_additional_01}
\clearpage

\additionalcomparisonpage{2}{Fireworks (top) and Coffee volcano (bottom).}{fig:video_additional_02}

\clearpage
\subsection{Text-to-Video Generation on Wan2.1-T2V-14B}
\label{sec:additional_wan14b}
\figrangeref{fig:video_14b_additional_01}{fig:video_14b_additional_02} compare pretrained Wan2.1-T2V-14B (NFE~$=\nfecfg{50}$), Wan2.1-T2V-14B-rCM (NFE~$=4$), and \method{} at step~700 (NFE~$=4$) on six additional prompts at $1280\times720$ resolution, showing six evenly spaced frames per row.

\newsavebox{\additionalfourteenbcaption}
\newlength{\additionalfourteenbheight}
\newcommand{\additionalfourteenbpage}[3]{%
  \par
  \begingroup
  \captionsetup{hypcap=false,position=bottom}%
  \setlength{\parskip}{0pt}%
  \setlength{\belowcaptionskip}{0pt}%
  \setbox\additionalfourteenbcaption=\vbox{%
    \hsize=\textwidth
    \captionof{figure}{\textbf{Additional Wan2.1-T2V-14B comparisons.} #2}%
    \label{#3}%
  }%
  \setlength{\additionalfourteenbheight}{%
    \dimexpr\textheight-\pagetotal-\pagedepth
    -\ht\additionalfourteenbcaption-\dp\additionalfourteenbcaption-0.5pt\relax}%
  \ifdim\pagetotal>0pt
    \addtolength{\additionalfourteenbheight}{-6pt}%
    \vskip6pt
  \fi
  \nointerlineskip
  \vbox{%
    \hbox to \textwidth{\hfil
      \includegraphics[page=#1,width=\textwidth,height=\additionalfourteenbheight,keepaspectratio]{fig/video_qualitative_14b_additional_graphic.pdf}%
      \hfil}%
    \nointerlineskip
    \box\additionalfourteenbcaption
  }%
  \endgroup
}
\additionalfourteenbpage{1}{Candle monster (top), Birthday candles (middle), and Golden retriever (bottom).}{fig:video_14b_additional_01}
\clearpage

\additionalfourteenbpage{2}{Winter portrait (top), Blue gown (middle), and Wishing well (bottom).}{fig:video_14b_additional_02}

\clearpage
\subsection{Joint Audio--Video Generation on MiniMax-H3}
\label{sec:additional_h3}
\figrangeref{fig:h3_additional_01}{fig:h3_additional_02} show four high-scoring cases selected after evaluation from the 60-prompt MiniMax-H3 subset, all at seed~1. We show the initial Pika LoRA and the \method{} checkpoint obtained by directly training it for 400 updates, alongside FastH3~v2 and SMD~T2VA~\citep{zhang2026smd}.

\par\noindent\begin{minipage}{\linewidth}
\centering
\captionsetup{hypcap=false,position=bottom}
\includegraphics[page=1,width=.95\linewidth]{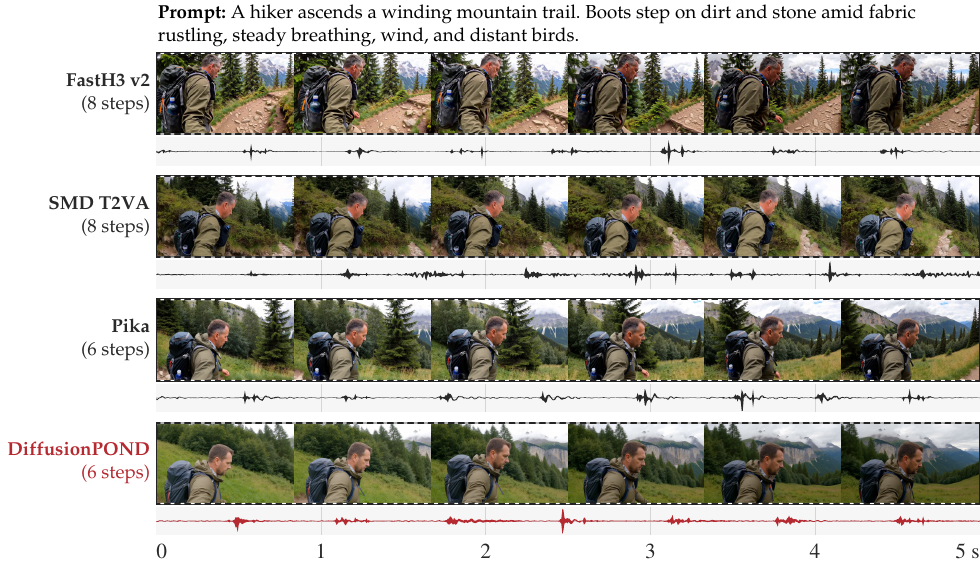}\par
\smallskip
\includegraphics[page=2,width=.95\linewidth]{fig/h3_qualitative_additional_graphic.pdf}
\captionof{figure}{\textbf{Additional MiniMax-H3 comparisons.} Hiking (top) and golden retriever (bottom). Each row shows six frames at matched times and an independently peak-normalized waveform on the same 0--5\,s axis. Prompts are abridged.}
\label{fig:h3_additional_01}
\end{minipage}\par

\clearpage

\par\noindent\begin{minipage}{\linewidth}
\centering
\captionsetup{hypcap=false,position=bottom}
\includegraphics[page=3,width=.95\linewidth]{fig/h3_qualitative_additional_graphic.pdf}\par
\smallskip
\includegraphics[page=4,width=.95\linewidth]{fig/h3_qualitative_additional_graphic.pdf}

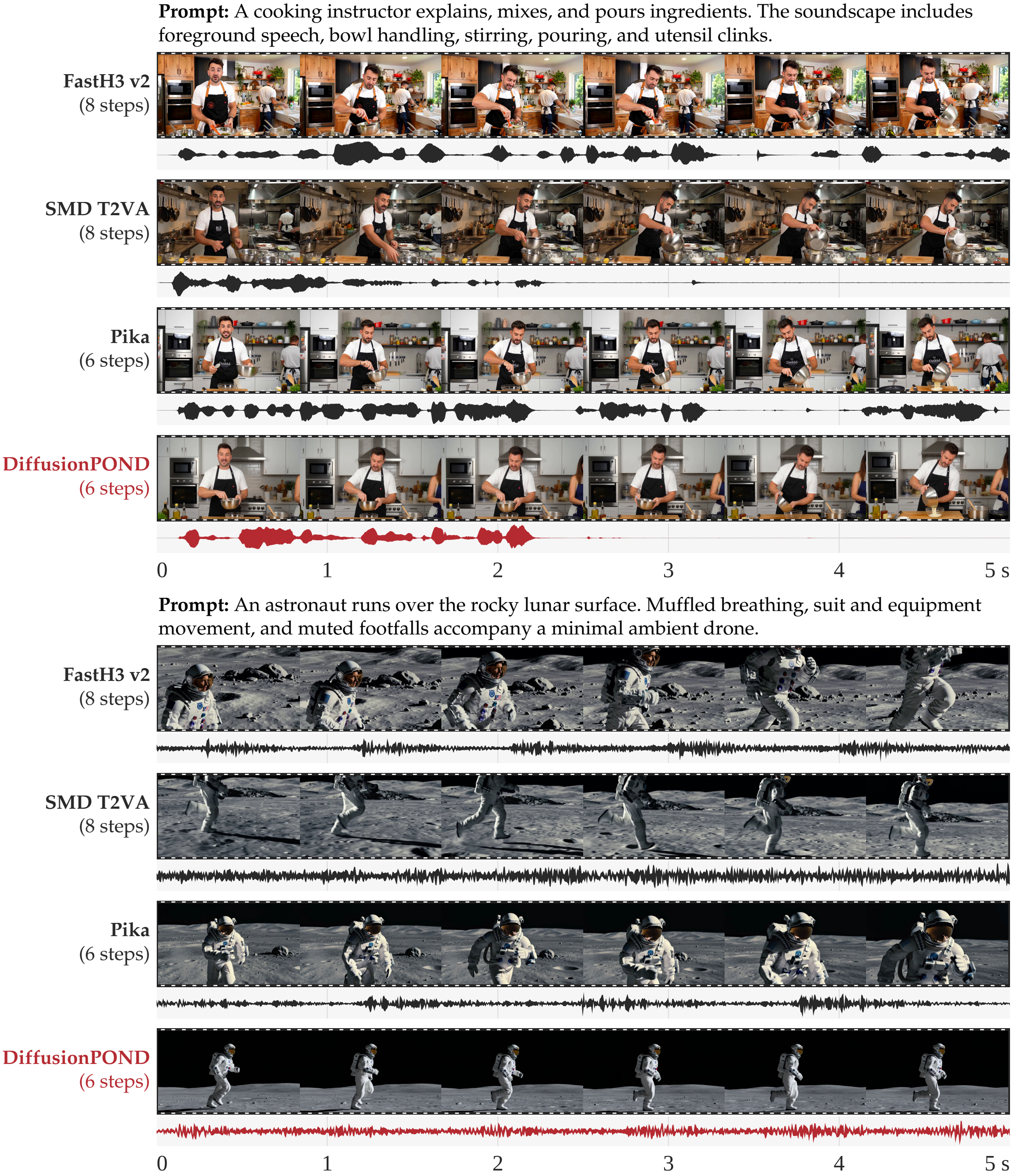
\captionof{figure}{\textbf{Additional MiniMax-H3 comparisons.} Cooking tutorial (top) and an astronaut running on the Moon (bottom). The row order, frame times, and waveform normalization match \figref{fig:h3_additional_01}.}
\label{fig:h3_additional_02}
\end{minipage}\par

\clearpage

\section{Theoretical Analysis}
\label{sec:theory}
We suppress conditioning on $\vc$, as results extend by averaging over $\vc$. In expectations, $r$ denotes the sampled reward. Clean policies precede noising, and scores apply to noisy marginals at $0<t<1$. Here $m$ is the round and $k$ is the retained count.

\begin{assumption}[Common setup]
Assume finite expectations, domination to exchange limits and integration, and vanishing boundary terms. The reference, positive, and negative policies remain fixed within an update, even at $\beta=0$.
\end{assumption}

\subsection{Rank Selection and the RL Objective}
\label{sec:theory_bon}
Ranking and quantile weighting are established tools in distributional optimization~\citep{ollivier2017igo}. Here we specialize the positive and negative distributions to finite-candidate rank selection, characterizing this construction through explicit density formulas and a rank-reward interpretation. Density ratios below denote Radon--Nikodym derivatives with respect to the reference measure, requiring no evaluable generator likelihood.

Let $F(u)=\Prob{\vx\sim\pi_{\vthetaema}}{r(\vx)\leq u}$ be the reference reward cumulative distribution function (CDF), where $u\in\R$ is a reward threshold. When the reward is atomless, $F(r(\vx))$ is its percentile.

\begin{proposition}[Positive and negative rank-selected policies]
\label[proposition]{prop:selection}
Let $N\geq1$ independent candidates be drawn from $\pi_{\vthetaema}$ and sorted by increasing reward. For scalar weights $0\leq w_1\leq\cdots\leq w_N$ summing to one, select rank $i$ with probabilities $w_i$ and $w_{N+1-i}$ to define $\pipos$ and $\pineg$, respectively, denoting the corresponding operators on a reference policy by $T^+$ and $T^-$. For reward percentile $v\in[0,1]$, define
\begin{equation}
 h(v)=N\sum_{i=1}^N w_i\binom{N-1}{i-1}
          v^{i-1}(1-v)^{N-i}.
 \label{eq:rank_multiplier}
\end{equation}
Then $h$ is nondecreasing, $\int_0^1h(v)\,\dd v=1$, and $0\leq h(v)\leq Nw_N$. If the reference reward is atomless, the selected policies satisfy
\begin{equation}
 \pipos(\vx)=\pi_{\vthetaema}(\vx)h(F(r(\vx))),\qquad
 \pineg(\vx)=\pi_{\vthetaema}(\vx)h(1-F(r(\vx))).
\label{eq:rank_policies}
\end{equation}
With or without ties, rewards under $\pipos$ stochastically dominate reference rewards, which stochastically dominate rewards under $\pineg$. In particular,
\begin{equation}
 \E_{\pipos}r\geq\E_{\pi_{\vthetaema}}r\geq\E_{\pineg}r.
 \label{eq:selection_improvement}
\end{equation}
Here stochastic dominance means an equal or greater probability of exceeding every reward threshold.
\end{proposition}
\begin{proof}
For an atomless reward, a candidate of percentile $v$ has rank $i$ when exactly $i-1$ of the other $N-1$ candidates have smaller rewards. Its selection probability is the corresponding binomial probability times $w_i$. Summing over ranks and $N$ exchangeable positions gives \eqref{eq:rank_multiplier}. Reversing ranks replaces $v$ by $1-v$. Each binomial basis term integrates to $1/N$, proving normalization. The number of other candidates below this percentile is binomial and stochastically increases with $v$. Its increasing expected rank weight proves monotonicity. Every rank weight is at most $w_N$, giving the bound. Nonuniform monotone weights give strictly increasing $h$ on $(0,1)$.

For any increasing bounded function $g$ of reward, the values $g(r(\vx_{(i)}))$ are sorted. Their weighted average with increasing weights is at least their uniform average, by the nonnegative covariance of two sorted sequences. Reversed weights give the opposite inequality. Taking expectations and choosing $g(r)=\mathbf{1}\{r>u\}$ proves stochastic dominance, including ties. Integrability then gives \eqref{eq:selection_improvement}.
\end{proof}

\begin{remark}[Reward ties]
Break ties by i.i.d. continuous keys independent of the candidates, ordering by reward then key. Define $F_-(u)=\Prob{\pi_{\vthetaema}}{r<u}$ and
\begin{equation}
 H(v)=\int_0^v h(v')\,\dd v',\qquad 0\leq v\leq1.
 \label{eq:rank_cdf}
\end{equation}
At $u=r(\vx)$ with $F(u)>F_-(u)$, the exact ratios are
\begin{equation}
 \frac{\pipos(\vx)}{\pi_{\vthetaema}(\vx)}
 =\frac{H(F(u))-H(F_-(u))}{F(u)-F_-(u)},\qquad
 \frac{\pineg(\vx)}{\pi_{\vthetaema}(\vx)}
 =\frac{H(1-F_-(u))-H(1-F(u))}{F(u)-F_-(u)}.
\label{eq:selection_ties}
\end{equation}
The extended percentile is uniform on $[F_-(u),F(u)]$, so averaging $h(v)$ or $h(1-v)$ on that interval yields the ratios. At zero width, continuity of $h$ gives the limits $h(F(u))$ and $h(1-F(u))$, recovering \eqref{eq:rank_policies}. Original-index tie-breaking yields the same marginal policies by exchangeability of tied i.i.d. candidates.
\end{remark}

\paragraph{The regularized rank reward.}
For atomless reference rewards, substituting \eqref{eq:rank_policies} into the reverse KL divergence gives
\begin{equation}
\KL(\pi_{\vtheta}\|\pipos)
 =\KL(\pi_{\vtheta}\|\pi_{\vthetaema})
 -\E_{\pi_{\vtheta}}\log h(F(r(\vx))),
\label{eq:rank_rl}
\end{equation}
for a policy absolutely continuous with respect to the reference, provided the terms in the KL identity are finite. Positive matching optimizes a rank reward with reference-KL regularization. The exact positive target solves
\begin{equation}
 \underset{\pi}{\operatorname{maximize}}\quad
 \E_{\pi}\log h(F(r))-\KL(\pi\|\pi_{\vthetaema}).
 \label{eq:rank_rl_variational}
\end{equation}
In the presence of ties, $h(F(r))$ is replaced by the positive ratio in \eqref{eq:selection_ties}. While these identities hold for clean policies, noisy matching is not asserted to optimize the original raw-reward expectation. Finally, selection is invariant to strictly increasing reward transformations because they preserve ranks.

\subsection{BoN and Top-\texorpdfstring{$k$}{k} Special Cases}
\label{sec:theory_topk}
\paragraph{Best and worst of $N$.}
Setting $w_N=1$ in \eqref{eq:rank_multiplier} gives $h(v)=Nv^{N-1}$ and $H(v)=v^N$. For atomless reference rewards,
\begin{equation}
 \pipos(\vx)=N\pi_{\vthetaema}(\vx)F(r(\vx))^{N-1},\qquad
 \pineg(\vx)=N\pi_{\vthetaema}(\vx)[1-F(r(\vx))]^{N-1}.
\label{eq:bon_special_case}
\end{equation}
The rank reward is $\log N+(N-1)\log F(r)$, recovering the BoN matching interpretation in BOND~\citep{sessa2024bond}. Its additive constant does not affect policy optimization.

\paragraph{Top and bottom $k$ of $N$.}
For $1\leq k\leq N$, use $w_i=\mathbf{1}\{i>N-k\}/k$. A sample of percentile $v$ belongs to the top $k$ exactly when at most $k-1$ other candidates have larger rewards. Therefore
\begin{equation}
 h_{N,k}(v)=\frac{N}{k}\sum_{i=N-k+1}^{N}
   \binom{N-1}{i-1}v^{i-1}(1-v)^{N-i}.
 \label{eq:topk_multiplier}
\end{equation}
For atomless rewards, substitute this multiplier into \eqsref{eq:rank_policies,eq:rank_rl} to obtain the Top-$k$/Bottom-$k$ policies and their regularized rank reward. With ties, use its integral in \eqref{eq:selection_ties}. Top-$k$ means uniform selection among the top $k$, not selection of the $k$th-ranked candidate. The case $k=1$ is BoN/WoN. At $k=N$, $h=1$ and both policies equal the reference. Increasing $k$ cannot be modeled by replacing $N$ with $N/k$ in the BoN power function.

\paragraph{Balanced partition and DiffusionNFT.}
When $N$ is even and $k=N/2$, Top-$k$ and Bottom-$k$ partition all candidate indices under a shared ordering, including the tie-breaking rule. Choosing either half with probability $1/2$ and then drawing uniformly within it selects every index with probability $1/N$. Averaging over the i.i.d. reference candidates therefore gives
\begin{equation}
\pi_{\vthetaema}=\tfrac12\pipos+\tfrac12\pineg,
 \qquad \pi_{\vthetaema,t}=\tfrac12\pipos_t+\tfrac12\pineg_t.
\label{eq:balanced_partition}
\end{equation}
The first identity holds even with reward ties, while the second follows by applying the same forward noising kernel to all three policies and invoking its linearity.

This is the balanced case of the complementary positive/negative decomposition in DiffusionNFT~\citep{zheng2025diffusionnft}, with both class probabilities equal to $1/2$. Here the positive-class probability of a sample is its probability of ranking in the upper half against $N-1$ independent reference candidates, using exchangeable tie-breaking as in \appref{sec:theory_bon}. Averaging this probability under the reference gives $1/2$, and the two conditional policies are precisely $\pipos$ and $\pineg$.

\begin{proposition}[Selection strength and target shift]
\label[proposition]{prop:topk_strength}
For a fixed reference and $N$, increasing $k$ nonstrictly weakens positive stochastic dominance and negative stochastic suppression, and every Top-$k$ reward law stochastically dominates the reference reward law. The expected percentile and KL bound are given below.
\begin{equation}
 \E_{\pipos}F(r)=1-\frac{k+1}{2(N+1)},\qquad
 \KL(\pipos\|\pi_{\vthetaema})\leq\log\frac{N}{k}.
 \label{eq:topk_strength}
\end{equation}
The percentile identity assumes an atomless reward law, while the KL bound applies to either selector with or without ties.
\end{proposition}
\begin{proof}
Pointwise averages of increasing bounded functions over Top-$k$ are nonincreasing in $k$ and at least the average over all candidates, and taking expectations proves the ordering. The argument reverses for Bottom-$k$. Under atomless rewards, percentiles are uniform and the $i$th expected order statistic is $i/(N+1)$, whose average over the top $k$ gives the first formula. For either selector, the selected-to-reference density ratio is $N/k$ times the conditional inclusion probability, so at most $N/k$ including ties. Taking the selected expectation of its logarithm yields the KL bound.
\end{proof}

The bound controls target shift from the current reference. At $k=N$, both policies equal the reference: the ideal $\rho<1$ optimum is the reference and $\rho=1$ contrast vanishes. Keeping WoN while widening only the positive selection would retain contrast. For $k>N/2$, the selected candidate sets overlap.

\begin{proposition}[Sensitivity of Top-$k$ selection]
\label[proposition]{prop:topk_tv}
For policies $\mu,\nu$, define $\TV(\mu,\nu)=\sup_A\abs{\mu(A)-\nu(A)}$ over measurable events $A$. Fix Top-$k$ weights for $T^+$, with the same reward and consistent tie-breaking under both policies. Let $M\sim\operatorname{Binomial}(N,\TV(\mu,\nu))$. Then
\begin{equation}
 \TV(T^+(\mu),T^+(\nu))
 \leq\E\min\{1,M/k\}
 \leq\min\{1,\tfrac Nk\TV(\mu,\nu)\}.
 \label{eq:topk_tv}
\end{equation}
The same bound holds for the Bottom-$k$ operator $T^-$.
\end{proposition}
\begin{proof}
Maximally couple each pair of candidates and take $N$ independent copies. There are $M$ unequal pairs. Share the independent tie-breaking keys between paired positions so that common candidates keep their relative order. Replacing one candidate changes the uniform empirical top-$k$ policy by TV at most $1/k$: either it is absent on both sides, it replaces a selected member, or it moves one common member across the cutoff. The triangle inequality over $M$ replacements bounds the conditional TV by $\min(1,M/k)$. Mixing these empirical policies and applying convexity of TV gives the first inequality. Concavity of the clipped linear function gives the second. Reversing rewards proves the negative version.
\end{proof}

At $k=1$, the first bound equals $1-(1-\TV(\mu,\nu))^N$, whereas at $k=N$, the selector is the identity and the bound reduces to $\TV(\mu,\nu)$. Increasing $k$ reduces both this worst-case amplification and the selection gain.

\subsection{The On-Policy Case: \texorpdfstring{$\beta=0$}{beta = 0}}
\label{sec:theory_onpolicy}
At $\beta=0$, reference and online policies coincide at collection, but nonuniform monotone weights alter the selected policy for nonconstant rewards, so that even at $\rho=0$ the two critics fit different distributions.

\begin{theorem}[Ideal iterative improvement]
\label{thm:iterative_bon}
Let $F_m$ be the reward CDF of $\pi_{\vtheta_m}$ at update round $m$. Fix nonuniform monotone rank weights and use fresh independent candidates. With $\beta=\rho=0$, exactly matching each round's clean positive policy gives
\begin{equation}
 F_{m+1}(u)=H(F_m(u)).
 \label{eq:iterated_cdf}
\end{equation}
Since $H(v)<v$ for $0<v<1$, reward improves by first-order stochastic dominance, strictly in expectation for integrable nonconstant rewards. For bounded rewards, its expectation converges to the initial essential supremum. These statements include ties. For BoN, $F_m(u)=F_0(u)^{N^m}$. For Top-$k$, use the integral of $h_{N,k}$, with strict improvement when $k<N$.
\end{theorem}
\begin{proof}
The selected reward CDF is the integral of the rank multiplier over the extended percentiles up to $F_m(u)$, including complete tie intervals, and is therefore $H(F_m(u))$. Because the weights are nonuniform and monotone, the multiplier $h$ is strictly increasing with mean one, so its integral up to any interior point is strictly smaller than that point. This yields first-order stochastic dominance, with a strictly larger expectation for nonconstant integrable rewards. Iterating this update produces decreasing CDF values, and for $F_0(u)<1$ their limit must be a fixed point of continuous $H$ below one, which can only be zero. This establishes concentration near the initial essential supremum, with boundedness guaranteeing expected-reward convergence. Uniform weights, including Top-$N$, instead yield $H(v)=v$.
\end{proof}

The BoN case recovers the iterative-selection principle in BOND~\citep{sessa2024bond}. Selection alone cannot discover rewards outside the initial support, and weaker selection does not guarantee long-term diversity preservation. These guarantees describe exact distribution updates rather than individual neural-network steps, so finite fitting error can outweigh selection gains (\thmref{thm:reward_bound}). The analysis in \appref{sec:clean_fixed_points} extends the clean convergence result to $0<\rho<1$.

\begin{remark}[Why the target must stay fixed within a round]
Let the reference vary with a clean policy $\pi$ under which the reward distribution is atomless with CDF $F$, so that $F(r(\vx))$ is uniform on $(0,1)$ for $\vx\sim\pi$. Applying the selection operator $T^+$ to this moving reference yields
\begin{equation}
 \KL(\pi\|T^+(\pi))=-\int_0^1\log h(v)\,\dd v.
 \label{eq:onpolicy_constant}
\end{equation}
Because the density ratio is a percentile function, this quantity depends only on the fixed selection weights and $N$. It equals $N-1-\log N$ for BoN, with $h_{N,k}$ substituted for Top-$k$. Similarly, defining $h_\rho(v)=(1-\rho)+\rho h(1-v)$ for the mixture yields
\begin{equation}
 \KL\big((1-\rho)\pi+\rho T^-(\pi)\|T^+(\pi)\big)
 =\int_0^1h_\rho(v)\log\frac{h_\rho(v)}{h(v)}\,\dd v,
 \label{eq:onpolicy_mixture_constant}
\end{equation}
For clean atomless policies, both objectives are constant in $\pi$ when the targets move with it. Within-round matching instead freezes the targets constructed from $\pi_{\vtheta_m}$ during optimization.
\end{remark}

\subsection{The Mixture Objective and the Endpoints of \texorpdfstring{$\rho$}{rho}}
\label{sec:theory_rho}

\begin{proposition}[Exact mixture gradient and its limit]
\label[proposition]{prop:mixture_gradient}
Fix positive and negative policies $\pipos,\pineg$, and let $G_{\vtheta}$ be differentiable with parameter-independent sampling noise. For $0\leq\rho<1$, assume that the noised densities are smooth and positive, with dominated and integrable parameter derivatives and score integrands. Then \eqref{eq:bend_gradient} is the gradient of \eqref{eq:bend_objective}. At a fixed noise level $t$, if the first variation at $\pineg_t$ is likewise dominated, the centered limit is
\begin{equation}
 \lim_{\rho\uparrow1}
 \frac{\KL(\pi_{\mathrm{mix},t}\|\pipos_t)-\rho\KL(\pineg_t\|\pipos_t)}{1-\rho}
 =\E_{\pi_{\vtheta,t}}\log\frac{\pineg_t}{\pipos_t}.
\label{eq:centered_limit}
\end{equation}
Averaging with $\lambda(t)$ gives \eqref{eq:rho_one} when domination also holds over $t$, while gradient convergence additionally requires domination of the score integrands as $\rho\uparrow1$.
\end{proposition}
\begin{proof}
Fix $t$. Because only $\pi_{\vtheta,t}$ depends on the generator parameters, $\nabla_{\vtheta}\pi_{\mathrm{mix},t}=(1-\rho)\nabla_{\vtheta}\pi_{\vtheta,t}$. Combining this identity with $\int\nabla_{\vtheta}\pi_{\vtheta,t}\,\dd\vx_t=0$ yields
\begin{equation}
\nabla_{\vtheta}\frac{\KL(\pi_{\mathrm{mix},t}\|\pipos_t)}{1-\rho}
 =\int(\nabla_{\vtheta}\pi_{\vtheta,t})
       \log\frac{\pi_{\mathrm{mix},t}}{\pipos_t}\,\dd\vx_t.
\label{eq:mixture_variation}
\end{equation}
The right-hand side differentiates the expectation of a test function equal to $\log(\pi_{\mathrm{mix},t}/\pipos_t)$ at current parameters. Reparameterizing that expectation gives the sample-space score difference in \eqref{eq:bend_gradient}, and averaging over $t$ completes the proof of the gradient identity. The log ratio is frozen at current parameters only when representing the first variation, while the original objective still depends on the mixture.

For the endpoint, write $\pi_{\mathrm{mix},t}=\pineg_t+(1-\rho)(\pi_{\vtheta,t}-\pineg_t)$, so that a first-order expansion as $\rho\uparrow1$ yields
\begin{equation}
 \KL(\pi_{\mathrm{mix},t}\|\pipos_t)-\KL(\pineg_t\|\pipos_t)
 =(1-\rho)\int(\pi_{\vtheta,t}-\pineg_t)
         \log\frac{\pineg_t}{\pipos_t}\,\dd\vx_t
 +o(1-\rho).
\end{equation}
Adding $(1-\rho)\KL(\pineg_t\|\pipos_t)$ to the left-hand difference and dividing by $1-\rho$ leaves $\E_{\pi_{\vtheta,t}}\log(\pineg_t/\pipos_t)$ in the limit. This proves \eqref{eq:centered_limit}. The stated domination permits time averaging and gradient convergence.
\end{proof}

\paragraph{The endpoints of $\rho$.}
At $\rho=0$, \eqref{eq:bend_objective} is ordinary reverse-KL matching to the positive policy. At $\rho=1$, the online component vanishes from the comparison distribution, and the centered limit in \eqref{eq:centered_limit} gives
\begin{equation}
 \mathcal L_1(\vtheta)
 =\EEb{t,\vx_t\sim\pi_{\vtheta,t}}{
 \lambda(t)\log\frac{\pineg_t(\vx_t)}
                         {\pipos_t(\vx_t)}}.
 \label{eq:rho_one}
\end{equation}
This endpoint performs pure positive--negative contrast. For clean atomless rank selection, negating the log ratio in the endpoint objective gives $\log h(F(r))-\log h(1-F(r))$, nondecreasing with reward. BoN recovers $(N-1)\log[F(r)/(1-F(r))]$. These rank formulas do not carry over unchanged to noisy marginals. Intermediate $\rho$ retains the online-density term while adding contrast. A larger $\rho$ need not improve practical training.

\paragraph{Attraction and contrast.}
Differentiating $\pi_{\mathrm{mix},t}=(1-\rho)\pi_{\vtheta,t}+\rho\pineg_t$ with respect to $\vx_t$ and dividing by $\pi_{\mathrm{mix},t}$ gives
\begin{equation}
\vscore_{\mathrm{mix},t}
 =(1-\omega_t)\vscore_{\vtheta,t}
   +\omega_t\vscore_{-,t},
 \qquad \omega_t(\vx_t)
 =\frac{\rho\pineg_t(\vx_t)}
         {\pi_{\mathrm{mix},t}(\vx_t)}.
\label{eq:mixture_score}
\end{equation}
Subtracting this identity from $\vscore_{+,t}$ gives \eqref{eq:matching_decomposition}. Because the weights are local responsibilities rather than global mixture proportions, the negative weight grows where its relative density is high. With both positive and negative policies fixed, the contrast term is the gradient of $\log(\pipos_t/\pineg_t)$ with respect to $\vx_t$. At $\rho=1$, \eqref{eq:rho_one} is linear in the current policy and has no self-density regularizer, so at a single noise level, a relaxed unrestricted density optimum can concentrate on maxima of $\pipos_t/\pineg_t$ or fail to exist when that ratio is unbounded.

\begin{proposition}[Ideal mixture optimum]
\label[proposition]{prop:mixture_optimum}
Fix strictly positive densities $\pipos,\pineg$ with respect to a common measure on their shared support, and let $0\leq\rho<1$. Among unrestricted densities $\pi$, assuming a finite objective value at the stated solution, the mixture-KL minimizer is
\begin{equation}
 \pi^*(\vx)=
 \frac{\big[C\pipos(\vx)
                  -\rho\pineg(\vx)\big]_+}{1-\rho},
 \label{eq:mixture_optimum}
\end{equation}
where $[\cdot]_+$ clips negative values to zero and $C>0$ normalizes $\pi^*$, with $C=1$ and $\pi^*=\pipos$ at $\rho=0$. For the clean selectors of \propref{prop:selection} with independent random tie-breaking, the reward under $\pi^*$ stochastically dominates the reward under the positive policy, and hence also the reference reward.
\end{proposition}
\begin{proof}
Write $\pi_{\mathrm{mix}}=(1-\rho)\pi+\rho\pineg$. Optimizing $\pi$ is equivalent to minimizing $\KL(\pi_{\mathrm{mix}}\|\pipos)$ subject to $\pi_{\mathrm{mix}}\geq\rho \pineg$ and $\int \pi_{\mathrm{mix}}=1$. Stationarity and complementary slackness give
\begin{equation}
 \pi_{\mathrm{mix}}^*=\max(\rho \pineg,C\pipos).
\end{equation}
The integral of this expression increases continuously from $\rho$ to infinity as $C$ increases, so density normalization uniquely determines $C$. Convexity of KL makes these conditions sufficient. Substituting $\pi^*=(\pi_{\mathrm{mix}}^*-\rho \pineg)/(1-\rho)$ proves \eqref{eq:mixture_optimum}.

For clean selection, the positive-to-reference density ratio increases weakly with reward and the negative-to-reference ratio decreases weakly. This ordering also holds at ties because \eqref{eq:selection_ties} averages the two rank multipliers over ordered percentile intervals. Hence $\pi^*/\pipos=[C-\rho\pineg/\pipos]_+/(1-\rho)$ is nondecreasing in reward and has mean one under $\pipos$. Its covariance with $\mathbf{1}\{r>u\}$ is nonnegative for every threshold $u$, proving stochastic dominance.
\end{proof}

The proposition shows how increasing the role of negative samples can suppress low-ratio regions through the positive-part operation. It does not assume that the mixture can match the positive policy exactly, as that would require $\pipos\geq\rho\pineg$ everywhere, which need not hold. At a fixed noise level, \eqref{eq:mixture_optimum} also describes an unrestricted density optimization, but its optimizer need not be a realizable Gaussian-smoothed generator policy, and the clean reward-dominance conclusion does not transfer to that relaxed noisy problem. For uniform rank weights, including $N=1$ and Top-$N$, both selected policies equal the reference, so that $\rho<1$ simply matches it, while the $\rho=1$ score difference is zero.

\subsection{Fixed Points and the Limiting Clean Policy}
\label{sec:clean_fixed_points}
At $\beta=0$, the single-round optimum in \propref{prop:mixture_optimum} defines an update on clean policies. At round $m$, draw $N$ independent candidates from the current policy $\pi_m$ and break reward ties with independent random keys. Hold the resulting population laws $T^+(\pi_m)$ and $T^-(\pi_m)$ fixed and let $\pi_{m+1}$ minimize the mixture KL over all clean policies, assuming a finite minimum at every round.

\begin{theorem}[Fixed points and limiting policy]
\label{thm:clean_fixed_points}
Fix a bounded deterministic reward $r$, nonuniform monotone rank weights as in \propref{prop:selection}, and $0\leq\rho<1$. A policy is a fixed point if and only if its reward is almost surely constant. From any initial policy $\pi_0$, the expected reward converges to $r_\star=\operatorname*{ess\,sup}_{\pi_0}r$. If the highest reward set $S_\star=\{\vx:r(\vx)=r_\star\}$ has positive initial mass, then
\begin{equation}
 \TV\bigl(\pi_m,\pi_0(\cdot\mid S_\star)\bigr)
 =1-\pi_m(S_\star)\longrightarrow 0.
 \label{eq:clean_policy_limit}
\end{equation}
This limit uniquely minimizes $\KL(\nu\|\pi_0)$ among policies $\nu\ll\pi_0$ with $\E_\nu r=r_\star$.
\end{theorem}
\begin{proof}
Let $F_m$ be the reward CDF under $\pi_m$. The positive selector has reward CDF $H(F_m(u))$ by \thmref{thm:iterative_bon}, and $\pi_{m+1}$ stochastically dominates it in reward by \propref{prop:mixture_optimum}. Since $H$ is nondecreasing, iteration gives
\begin{equation}
 F_{m+1}(u)\leq H(F_m(u)),\qquad F_m(u)\leq H^{\circ m}(F_0(u)),
 \label{eq:clean_cdf_bound}
\end{equation}
where $H^{\circ m}$ denotes $m$ compositions of $H$. For nonconstant rewards there is a threshold $u$ with $0<F_m(u)<1$. Since $H(v)<v$ on $(0,1)$, the update strictly reduces $F_m(u)$. For constant rewards both selectors equal $\pi_m$, and \eqref{eq:mixture_optimum} returns $\pi_m$. This proves the fixed-point characterization.

For every $u<r_\star$, $F_0(u)<1$ and $H^{\circ m}(F_0(u))\to0$ by \thmref{thm:iterative_bon}. Each update is absolutely continuous with respect to the current policy, so $r\leq r_\star$ almost surely at every round. Boundedness then gives $\E_{\pi_m}r\to r_\star$.

If $\pi_0(S_\star)>0$, taking the left limit at $r_\star$ in \eqref{eq:clean_cdf_bound} gives $1-\pi_m(S_\star)\leq H^{\circ m}(1-\pi_0(S_\star))\to0$. By \eqsref{eq:selection_ties,eq:mixture_optimum}, each update reweights the current policy by a function of reward alone. Hence $\pi_m(\cdot\mid S_\star)=\pi_0(\cdot\mid S_\star)$, which gives \eqref{eq:clean_policy_limit}. Every $\nu\ll\pi_0$ with $\E_\nu r=r_\star$ assigns unit mass to $S_\star$. For such a policy,
\begin{equation*}
 \KL(\nu\|\pi_0)=\KL\bigl(\nu\|\pi_0(\cdot\mid S_\star)\bigr)-\log\pi_0(S_\star).
\end{equation*}
The first term vanishes only at the stated limit.
\end{proof}

If $\pi_0(S_\star)=0$, every finite iterate also assigns zero mass to $S_\star$, although \eqref{eq:clean_cdf_bound} gives concentration arbitrarily close to $r_\star$. The same bound explains the instability of a suboptimal fixed point at reward $u$. Adding any positive mass above $u$ gives $F_0(u)<1$ for the perturbed policy, so its mass at or below $u$ tends to zero.

\begin{proposition}[Finite convergence under Top-$k$ selection]
\label[proposition]{prop:clean_topk_finite}
Under the assumptions of \thmref{thm:clean_fixed_points}, use Top-$k$ and Bottom-$k$ with $k<N$ and $0<\rho<1$. There exists $v_0>0$ such that one update removes any lower reward tail $\{r\leq u\}$ or $\{r<u\}$ of current mass at most $v_0$. If $\pi_0(S_\star)>0$, the policy reaches $\pi_0(\cdot\mid S_\star)$ in finitely many rounds.
\end{proposition}
\begin{proof}
The Top-$k$ multiplier in \eqref{eq:topk_multiplier} satisfies $h(0)=0<h(1)$. By continuity, choose $v_0\in(0,1/2)$ with $h(v_0)\leq\rho h(1-v_0)$. On a lower tail of mass at most $v_0$, the positive-to-reference density ratio is at most $h(v_0)$ and the negative-to-reference ratio is at least $h(1-v_0)$. The same bounds hold across ties by \eqref{eq:selection_ties}. Normalization of $\max(\rho\pineg,C\pipos)$ gives $C\leq1$, so \eqref{eq:mixture_optimum} assigns zero mass to the tail. When $\pi_0(S_\star)>0$, \eqref{eq:clean_policy_limit} brings the mass of $\{r<r_\star\}$ below $v_0$ after finitely many rounds. The next update removes this tail and preserves the conditional policy on $S_\star$.
\end{proof}

\subsection{EMA Lag and the Endpoints of \texorpdfstring{$\beta$}{beta}}
\label{sec:theory_beta}
At update round $m$, the EMA reference is refreshed after updating the generator:
\begin{equation}
 \vthetaema_{m+1}
 =\beta\vthetaema_m+(1-\beta)\vtheta_{m+1},
 \qquad \vthetaema_0=\vtheta_0.
 \label{eq:ema_reference}
\end{equation}
At $\beta=0$, reference and online policies coincide when collecting candidates, while the selected policies remain fixed during the update. At $\beta=1$, the reference stays at initialization and its targets do not evolve. Intermediate $\beta$ smooths parameter changes while introducing lag. The EMA acts in parameter space. Expanding \eqref{eq:ema_reference} gives
\begin{equation}
 \vthetaema_m=\beta^m\vtheta_0
 +(1-\beta)\sum_{\ell=1}^m\beta^{m-\ell}\vtheta_\ell.
 \label{eq:ema_expansion}
\end{equation}
For a nonlinear generator, this does not imply an analogous mixture identity for $\pi_{\vthetaema_m}$. Total variation distance is defined as in \propref{prop:topk_tv}.

\begin{proposition}[Lag and selection-target shift]
\label[proposition]{prop:ema_lag}
Suppose each parameter step satisfies $\norm{\vtheta_{m+1}-\vtheta_m}_2\leq D$ for a bound $D\geq0$, and the EMA starts at $\vtheta_0$. Then
\begin{equation}
 \norm{\vtheta_m-\vthetaema_m}_2
 \leq
 \begin{cases}
 D\,\dfrac{\beta(1-\beta^m)}{1-\beta},&0\leq\beta<1,\\[5pt]
 mD,&\beta=1.
 \end{cases}
 \label{eq:ema_parameter_bound}
\end{equation}
If the clean output family has a continuity constant $L\geq0$ such that $\TV(\pi_{\vtheta},\pi_{\vtheta'})\leq L\norm{\vtheta-\vtheta'}_2$ for all parameter pairs, the off-policy distance at collection is at most
\begin{equation}
 \delta_m:=\TV(\pi_{\vtheta_m},\pi_{\vthetaema_m})
 \leq\min\{1,L\norm{\vtheta_m-\vthetaema_m}_2\}.
 \label{eq:ema_tv_bound}
\end{equation}
For either rank selector defined in \propref{prop:selection}, changing the candidate policy from $\pi_{\vtheta_m}$ to $\pi_{\vthetaema_m}$ changes the selected policy by at most
\begin{equation}
 1-(1-\delta_m)^N\ \leq\ N\delta_m
 \label{eq:selection_tv_bound}
\end{equation}
in total variation. For Top-$k$ or Bottom-$k$, the sharper coupling bound in \propref{prop:topk_tv} also applies, reducing the linear amplification factor from $N$ to $N/k$.
\end{proposition}
\begin{proof}
Let $e_m=\norm{\vtheta_m-\vthetaema_m}_2$ be the parameter lag. The EMA update and the triangle inequality imply
\begin{equation}
 e_m\leq\beta e_{m-1}+\beta D,\qquad e_0=0.
\end{equation}
Summing the geometric series gives \eqref{eq:ema_parameter_bound}. At $\beta=1$, the reference is $\vtheta_0$ and the bound follows by telescoping. The Lipschitz assumption gives \eqref{eq:ema_tv_bound}. For selection, couple one draw from each policy so that they agree with probability $1-\delta_m$. Take $N$ independent copies of this coupling and share tie-breaking keys and the sampled rank. If all paired draws agree, the selected outputs agree. The probability that any pair differs is $1-(1-\delta_m)^N$, which bounds the selected TV distance. The last inequality is the union bound.
\end{proof}

At $\beta=0$, $e_m=\delta_m=0$ at collection, while at $\beta=1$, targets stay anchored to initialization. For fixed $D$, the lag bound grows with $\beta$, but the measured lag need not increase because changing $\beta$ also changes the training trajectory.

\begin{remark}[Total variation bound under Gaussian smoothing]
Assume that the generators, coupled through shared sampling noise $\vz$, satisfy the following condition for a constant $L_G\geq0$ and all parameter pairs:
\begin{equation}
 \E_{\vz}\norm{G_{\vtheta}(\vz)-G_{\vtheta'}(\vz)}_2^2
 \leq L_G^2\norm{\vtheta-\vtheta'}_2^2.
\end{equation}
For fixed $0<t<1$, both parameterizations share the law of $\vz$. Given $\vz$, the noisy outputs have means $(1-t)G_{\vtheta}(\vz)$ and $(1-t)G_{\vtheta'}(\vz)$ with covariance $t^2\mI$. The KL divergence of the joint laws of sampling noise and noisy output equals the expectation over $\vz$ of their conditional Gaussian KL divergence. Marginalizing the common latent yields the first inequality in the chain, and the generator assumption yields the second:
\begin{equation*}
 \KL(\pi_{\vtheta,t}\|\pi_{\vtheta',t})
 \leq \frac{(1-t)^2}{2t^2}\E_{\vz}\norm{G_{\vtheta}(\vz)-G_{\vtheta'}(\vz)}_2^2
 \leq \frac{(1-t)^2L_G^2}{2t^2}\norm{\vtheta-\vtheta'}_2^2.
\end{equation*}
Applying Pinsker's inequality and the bound $\TV\leq1$ yields
\begin{equation}
 \TV(\pi_{\vtheta,t},\pi_{\vtheta',t})
 \leq\min\!\left\{1,\frac{1-t}{2t}L_G\norm{\vtheta-\vtheta'}_2\right\}.
 \label{eq:smoothed_lag_bound}
\end{equation}
Substituting \eqref{eq:ema_parameter_bound} controls noisy EMA lag. Because rank selection acts on clean outputs, the bound does not supply the clean $\delta_m$ in \eqref{eq:selection_tv_bound}.
\end{remark}

\subsection{A Reward Improvement Bound}
\label{sec:theory_reward_bound}
We now relate the positive and negative reward gaps to the error in distribution matching and the lag of the reference. This bound applies to any fixed positive and negative policies with the stated reward range. Let the reward lie in an interval of width $R\geq0$. For any two policies $\mu,\nu$, $\abs{\E_\mu r-\E_\nu r}\leq R\TV(\mu,\nu)$.

\begin{theorem}[One-round reward bound]
\label{thm:reward_bound}
Let $\vtheta$ and $\vtheta'$ be generator parameters before and after an update, with the reference and positive and negative policies fixed during the update. For $0\leq\rho<1$, define the clean distances
\begin{equation}
 \delta=\TV(\pi_{\vtheta},\pi_{\vthetaema}),\qquad
 \varepsilon=\TV\big((1-\rho)\pi_{\vtheta'}+\rho\pineg,\pipos\big),
\end{equation}
and the reward gaps
\begin{equation}
 \Delta_+=\E_{\pipos}r-\E_{\pi_{\vthetaema}}r,
 \quad
 \Delta_-=\E_{\pi_{\vthetaema}}r-\E_{\pineg}r.
\end{equation}
Then
\begin{equation}
 \E_{\pi_{\vtheta'}}r-\E_{\pi_{\vtheta}}r
 \geq\frac{\Delta_++\rho\Delta_- -R\varepsilon}{1-\rho}
       -R\delta.
 \label{eq:reward_bound}
\end{equation}
In addition, Pinsker's inequality gives
\begin{equation}
 \varepsilon\leq
 \sqrt{\tfrac12\KL\big((1-\rho)\pi_{\vtheta'}
                   +\rho\pineg\|\pipos\big)}.
 \label{eq:reward_pinsker}
\end{equation}
\end{theorem}
\begin{proof}
The bounded-reward TV inequality implies
\begin{equation}
 (1-\rho)\E_{\pi_{\vtheta'}}r
   +\rho\E_{\pineg}r
 \geq\E_{\pipos}r-R\varepsilon.
\end{equation}
Subtracting $(1-\rho)\E_{\pi_{\vthetaema}}r$ and dividing by $1-\rho$ gives the first term on the right-hand side of \eqref{eq:reward_bound}. Since $\E_{\pi_{\vtheta}}r\leq\E_{\pi_{\vthetaema}}r+R\delta$, the remaining term is $-R\delta$. Applying Pinsker to the two distributions defining $\varepsilon$ proves \eqref{eq:reward_pinsker}.
\end{proof}

For rank selection in \propref{prop:selection}, both reward gaps are nonnegative by \eqref{eq:selection_improvement}. The bound still holds for other constructions, but the signs of the gaps require separate justification. When $\beta=\rho=0$, the bound reduces to $\Delta_+-R\varepsilon$, guaranteeing strict improvement whenever $R\varepsilon<\Delta_+$. For $\beta>0$, \propref{prop:ema_lag} controls the additional lag term under its step-size and continuity assumptions. When $\rho>0$, the negative reward gap contributes $\rho\Delta_-$, while the matching error is amplified by $1/(1-\rho)$. This explains both a benefit and a sensitivity of contrast without asserting an optimal $\rho$. In general, exact mixture matching may be infeasible, so one cannot set $\varepsilon=0$ without checking that constraint, and the bound does not apply at $\rho=1$.

Finally, \eqref{eq:reward_pinsker} uses a \emph{clean} KL. Because Gaussian smoothing contracts distinguishability, a small noisy KL does not by itself upper-bound this clean error, and establishing such a converse requires additional assumptions. The theorem therefore supplies a conditional improvement guarantee that identifies the relevant errors, without claiming monotonic reward improvement for the practical, finitely fitted and truncated update in \secref{sec:method_implementation}.

\subsection{DMD Surrogate and Backpropagation}
\label{sec:theory_surrogate}
The raw displacement $\vd$ in \eqref{eq:generator_surrogate} uses the positive and mixture critics at the same $(\vx_t,t)$. For exact critics and $0<t<1$, \eqref{eq:velocity_score} gives
\begin{equation}
 \vd=t(\vv_{\vphi_{\mathrm{mix}}}-\vv_{\vphi_+})
 =\frac{t^2}{1-t}(\vscore_{+,t}-\vscore_{\mathrm{mix},t}).
 \label{eq:velocity_direction}
\end{equation}
Stopping gradients through the target yields the samplewise surrogate gradient $-2(\partial\vx_0/\partial\vtheta)^{\mathsf T}\vd$. With the full generator Jacobian,
\begin{equation}
 \frac{\partial\vx_t}{\partial\vtheta}
 =(1-t)\frac{\partial\vx_0}{\partial\vtheta}.
 \label{eq:noising_jacobian}
\end{equation}
Whenever the required expectations are finite and differentiation under the expectation is valid, the raw surrogate gradient therefore has the form of \eqref{eq:bend_gradient} with $\lambda(t)=2t^2/(1-t)^2$.

Our implementation replaces $\vd$ in the stopped target of \eqref{eq:generator_surrogate} with the normalized DMD~\citep{yin2024dmd2,yin2024dmd} displacement
\begin{equation}
 \vd_{\mathrm{norm}}=\frac{\vd}
 {\operatorname{mean}\abs{\vx_0-\vx_t+t\vv_{\vphi_+}(\vx_t,t)}+\numstab},
 \label{eq:practical_direction}
\end{equation}
where the mean averages coordinates and $\numstab>0$ is a fixed numerical stabilizer. The denominator uses the positive critic's clean prediction $\vx_t-t\vv_{\vphi_+}(\vx_t,t)$. The normalized surrogate has samplewise gradient $-2(\partial\vx_0/\partial\vtheta)^{\mathsf T}\vd_{\mathrm{norm}}$, with the effective weight
\begin{equation}
 \lambda_{\mathrm{eff}}
 =\frac{2t^2}{(1-t)^2}
   \frac{1}{\operatorname{mean}\abs{\vx_0-\vx_t+t\vv_{\vphi_+}(\vx_t,t)}+\numstab}.
 \label{eq:surrogate_weight}
\end{equation}
With exact critics and the full generator Jacobian, its gradient has the form of \eqref{eq:bend_gradient}, replacing $\lambda(t)$ by the detached $\lambda_{\mathrm{eff}}$. A fixed loss rescaling, such as coordinate averaging, changes only the overall constant. Because $\lambda_{\mathrm{eff}}$ depends on the generated and noised samples, this identity does not make the normalized surrogate the exact gradient of a KL objective with a fixed time-only weight. In addition, backward simulation further truncates the generator Jacobian, so the distributional guarantees above concern the stated ideal objectives.

\end{document}